\documentclass{article}
\usepackage{microtype,graphicx,booktabs,amsmath,amssymb,amsthm,hyperref}
\usepackage[preprint]{icml2027}
\renewcommand{\icmlruler}[1]{}
\newtheorem{theorem}{Theorem}[section]

\theoremstyle{definition}
\newtheorem{definition}{Definition}
\theoremstyle{plain}
\newcommand{\Bern}{\operatorname{Bern}}
\newcommand{\one}{\mathbf 1}
\newcommand{\Hb}{h_2}
\newcommand{\E}{\mathbb E}
\newcommand{\J}{J_p}
\icmltitlerunning{Information at the Boundary of Stochastic \texorpdfstring{$\alpha$}{alpha}-Cascades}
\begin{document}
\twocolumn[
\icmltitle{Information at the Boundary of Stochastic \texorpdfstring{$\alpha$}{alpha}-Cascades}
\begin{icmlauthorlist}\icmlauthor{Jaeyoung Choi}{gachon}\end{icmlauthorlist}
\icmlaffiliation{gachon}{Gachon University}
\icmlcorrespondingauthor{Jaeyoung Choi}{jychoi19@gachon.ac.kr}
\vskip .28in
]
\makeatletter
\global\icml@noticeprintedtrue
{\let\thefootnote\relax
 \footnotetext{Affiliation: Gachon University, South Korea.\\
 Email: \href{mailto:jychoi19@gachon.ac.kr}{\nolinkurl{jychoi19@gachon.ac.kr}}.}}
\makeatother
\begin{abstract}
In a stochastic cascade, a node may remain inactive even when
enough parents are active, making its activation threshold hard
to infer. We study recovery of the full vector of integer
thresholds from targeted interventions or shared passive
observations. With known parents, we identify the counts that
distinguish threshold candidates, characterize exact passive MAP
accuracy, and derive graph-wide budget bounds. We develop
BoundaryQuery (BQ) to allocate interventions across uncertain
targets and characterize when reallocating the final trial
improves joint recovery. With unknown parents, interventions on
a known input pool can recover a target's threshold, while
full-state passive observations can leave it unidentified.
On graphs with 16 independent star targets, at a budget of 192
trials or episodes, adaptive BQ achieved $89.01\%$ graph-wide
recovery, compared with $53.00\%$ for equal-allocation BQ and
$82.22\%$ for passive MAP. Matched-prefix experiments supported
the predicted final-trial gain.
\end{abstract}

\section{Introduction}
\begin{figure*}[t]
\centering
\includegraphics[width=.98\textwidth]{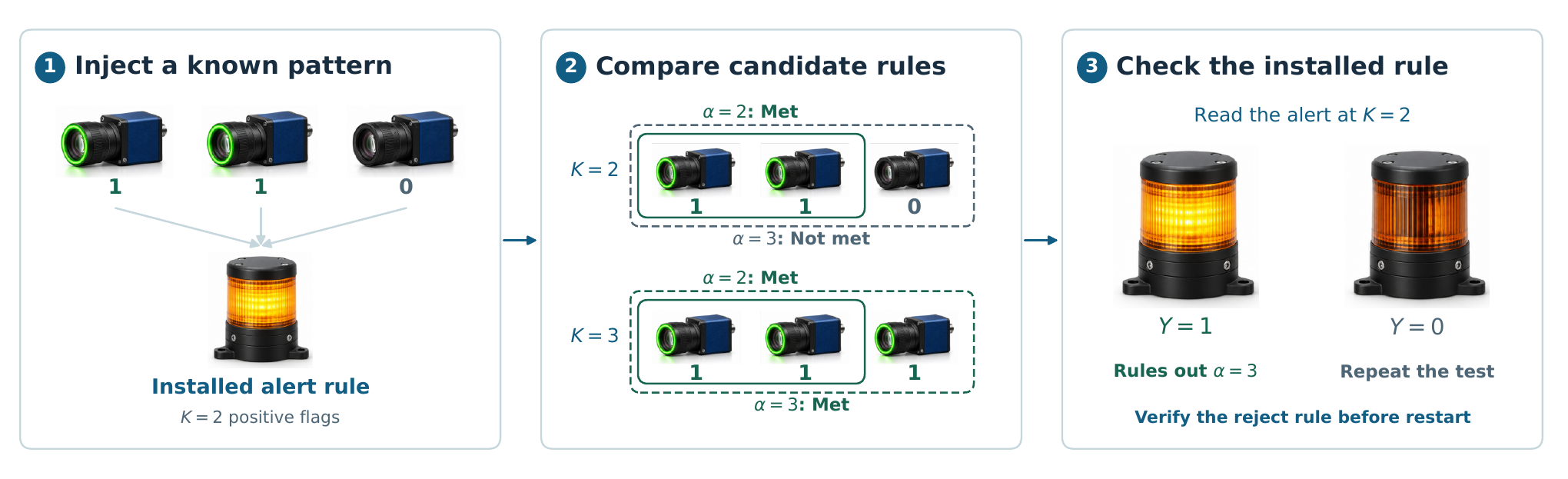}
\caption{Auditing a three-camera inspection rule. Lit cameras
represent positive flags, $K$ is their count, $\alpha$ is the
candidate threshold, and $Y=1$ denotes an alert. The solid and
dashed boxes mark the two- and three-flag requirements. With all
inputs connected, a rule alerts with probability $p$ when
$K\ge\alpha$ and stays silent otherwise. At $K=2$, the alert
probabilities for the two rules are $p$ and $0$, respectively.
At $K=3$, both probabilities are $p$.}
\label{fig:motivation}
\end{figure*}

After a controller is replaced, a manufacturing auditor may need
to verify how several camera checks are combined into a defect
alert. A threshold that is too low can send acceptable parts to
rework, while a threshold that is too high can let defects pass.
Production logs may rarely contain the input patterns needed to
distinguish these rules. Before restarting the line, the auditor
can inject specific patterns and observe the resulting alerts
(Figure~\ref{fig:motivation}).
We formalize this problem in a \emph{stochastic $\alpha$-cascade}. At each nonsource node, an integer threshold
specifies how many parents must be active before the node can
fire. A Bernoulli gate then determines whether an eligible node
fires. A zero response can therefore arise from either an unmet
threshold or a failed gate. A positive response, by contrast,
rules out every candidate above the active parent count under
the nominal model. We seek to recover the entire threshold
vector, with success requiring every target threshold to be
correct in the same run.
We ask three questions.
\emph{How should an active policy choose both the target node
and its parent count under a shared intervention budget?}
\emph{How many shared observational episodes suffice to recover
all thresholds when informative counts are rare at some nodes?}
\emph{When the parent set is unknown, what can interventions
identify that passive observations may leave unresolved?}
With known parents, a single active trial queries one target,
whereas a passive episode supplies a local record at every target.
The distinction matters at the graph level. Active recovery must
allocate trials across nodes, while passive recovery depends on
how often each node sees counts that separate its threshold
candidates. In a layered DAG, upstream thresholds affect those
counts, so graphs with the same local degrees can have different
passive sample requirements.

In this paper, we propose BoundaryQuery (BQ), which selects the next target
using its posterior MAP error and chooses the intervention count
by information gain. Each reply updates the selected node's
posterior. For passive recovery, we apply maximum a posteriori
(MAP) estimation to each node's record from the same episodes.
The one-sided response model yields an interval of MAP candidates.
Its two extreme tie rules have the same average error under a
uniform prior, although their accuracy can differ at a fixed
threshold. We also analyze the parent-unknown setting. Given
control over a known candidate pool, an active procedure recovers
the threshold by finding an inclusion-minimal eligible input set.
Full-state passive observations can leave the threshold unidentified.

Our main contributions are as follows.
(i) We develop BQ for graph-wide threshold recovery. It allocates
interventions to uncertain targets and selects counts by information
gain. We characterize when reallocating the final trial improves
the probability of recovering the full vector.
(ii) We derive node-level error formulas and graph-wide budget
bounds for active and passive recovery. With unknown parents,
we give a finite-trial active recovery guarantee and construct
two observationally indistinguishable DAGs with different
target thresholds.
(iii) We evaluate BQ against published active search rules
and compare graph-wide recovery with passive MAP at matched
budgets on independent stars and a layered DAG. A common-prefix
experiment tests the predicted gain from reallocating the final
trial, and handwritten-image vote replay with simulated gates
tests the passive error formulas.

\section{Related Work}
\paragraph{Threshold Cascades and Boolean Influence.}
\citet{granovetter1978,watts2002} study threshold-driven collective behavior. \citet{kempe2003} place threshold and independent-cascade rules in a common framework for influence maximization. Hypergraph variants model group thresholds and aggregate propagation \citep{xu2025}. Our inferential object is a fixed integer threshold in a known computational DAG, with one fresh node gate per reset. The pivotal event under product inputs is the influence event for a symmetric threshold function. Its connection with derivatives of monotone event probabilities is classical \citep{russo1982,odonnell2014}. Our goal is to recover fixed node thresholds across a known DAG from gated replies, using either targeted interventions or shared observations. The known edges let us isolate the number of interventions and episodes needed to identify the thresholds.

\paragraph{Noisy Ordered Search and Information Bounds.}
Sequential transmission and controlled interval estimation motivate updating ordered posteriors under noisy comparisons \citep{horstein1963,burnashev1974,shayevitz2011,waeber2013}. Noisy search has been studied for monotone response probabilities, symmetric errors, and optimal comparison complexity \citep{karp2007,gretta2024,dereniowski2025}. We study an ordered one-sided experiment obtained from the cascade definition, where positive replies rule out higher thresholds and negative replies provide graded evidence. The capacity and Fano arguments use standard information-theoretic tools \citep{cover2006,scarlett2019}. Boundary-local change of measure is related to action-indexed lower bounds in best-arm identification \citep{kaufmann2016}. Here a single action distinguishes each adjacent pair and the two divergence directions differ. This nested likelihood also yields a contiguous MAP set, yielding exact passive recovery rates and graph-wide episode bounds. In ordered search the learner can choose the next split directly. The corresponding passive problem is governed by how often the data supply a separating count.

\paragraph{Sequential Experimental Design.}
Expected information gain dates to \citet{lindley1956} and classical Bayesian design \citep{chaloner1995}. Modern work develops amortized and implicit policies, semi-amortized inference, and design for partially observed or constrained systems \citep{rainforth2024,foster2021,ivanova2021,hedman2025,perez2026,guo2026}. Information scores are also used in Bayesian active learning and batch selection \citep{houlsby2011,kirsch2019}. \citet{wang2025} study intervention selection for bivariate causal direction using Bayes factors. \citet{toth2022} target causal queries by integrating over structural uncertainty. In our problem the parent set and intervention effect on the input are given. The one-dimensional posterior CDF suffices for evaluating every local count. ECED weights candidate pairs and knowledge gradient scores the expected improvement in the final decision \citep{chen2017eced,frazier2008kg}. Graph-wide BQ uses this local search as an inner step and allocates interventions across targets under a common budget. Our evaluation separates gains from changing the next target from gains obtained by repeatedly reallocating trials over the entire budget.

\paragraph{Information for Computation and Vision.}
Adaptive submodularity characterizes a useful class of sequential observation problems \citep{golovin2011}, while quorum rules allow a cue to become more useful after other cues have been observed. Recent sequential design for visual reasoning acquires high-resolution evidence under a perceptual budget \citep{liu2026}. Our image schematic motivates where such a verifier could be used. We use image votes with simulated gates to test the passive recovery formulas under empirical count distributions.

\section{Model and Problem Formulation}
\label{sec:model}
In this section, we introduce the stochastic threshold model
and formalize active and passive recovery of the graph-wide
threshold vector.

\subsection{Stochastic \texorpdfstring{$\alpha$}{Alpha}-Cascade and Threshold Recovery}
We consider a threshold structural model on a finite directed acyclic graph (DAG). A \emph{stochastic $\alpha$-cascade} consists of a graph $G=(V,E)$, a joint distribution on its binary source states, and an integer threshold $\alpha_v\in[d_v]$ and gate success probability $p_v\in(0,1]$ for each nonsource $v$. Here $V$ and $E$ are the node and edge sets, $\operatorname{Pa}(v)$ is the parent set, $d_v=|\operatorname{Pa}(v)|$, and $[d_v]=\{1,\ldots,d_v\}$. Evaluating nodes in topological order gives
\begin{equation}
 \begin{aligned}
 X_v&=B_v\one\{K_v\ge\alpha_v\},\
 K_v&=\sum_{u\in\operatorname{Pa}(v)} X_u.
 \end{aligned}
 \label{eq:scm}
\end{equation}
Here $X_u\in\{0,1\}$ is the state of node $u$, $K_v$ counts the active parents, $B_v\sim\Bern(p_v)$ is the gate, $\Bern$ denotes a Bernoulli distribution, and $\one$ is the indicator. The gates are independent of the source states and of one another, with fresh draws across episodes. The source states may be dependent. The endpoints $\alpha_v=1$ and $\alpha_v=d_v$ make the node
eligible when at least one parent or all parents are active,
respectively (gated OR and AND).

\paragraph{Graph-wide recovery objective.}
Given a node set $V$, our goal is to recover the threshold vector
of the underlying DAG $G$, whether its parent sets are known or
unknown. Let $\mathcal V=\{v\in V:d_v\ge2\}$ denote the nodes
whose thresholds must be recovered. A node with one parent
has threshold one, and a source has no threshold. Let $A_v$ denote the unknown threshold at node $v$,
with true value $\alpha_v$ and estimate $\widehat A_v$. We estimate
the threshold vector $\alpha_{\mathcal V}=(\alpha_v)_{v\in\mathcal V}$
by $\widehat\alpha_{\mathcal V}=(\widehat A_v)_{v\in\mathcal V}$.
For a tolerable
graph-wide error probability $\delta_{\mathrm G}$, the objective is
\[
 P(\widehat\alpha_{\mathcal V}=\alpha_{\mathcal V})
 =P\!\left(\bigcap_{v\in\mathcal V}\{\widehat A_v=\alpha_v\}\right)
 \ge 1-\delta_{\mathrm G}.
\]
Thus, graph-wide recovery succeeds when every target threshold
is recovered correctly.

\paragraph{Assignment access with unknown parents.}
For a designated target, let $V_0$ be the known pool of
candidate inputs and let $S\subseteq V_0$ be its unknown,
nonempty parent set. An assignment-level trial clamps the
inputs in $X\subseteq V_0$ to one and the rest to zero, then
observes the target. At nominal rates, its positive-response
probability is $p\one\{|X\cap S|\ge a\}$ for unknown threshold
$a\in[|S|]$. 

Based on this, we introduce two different recovery protocols: (i) \emph{Active Recovery} and (ii) \emph{Passive Recovery}. 
\subsection{Active Recovery}
\label{sec:recovery-protocols}
\label{sec:graph-recovery-model}
In active recovery, we use controlled interventions at individual
nodes to estimate the graph-wide threshold vector.
\begin{definition}[Active Recovery]\label{def:active-recovery}
Let $b$ be the total number of intervention trials. Given
$\mathcal H_{t-1}=((v_i,k_i,y_i))_{i=1}^{t-1}$, the record
of chosen targets, counts, and replies, a policy $\pi$ picks
a target $v_t\in\mathcal V$ and a count
$k_t\in\{0,\ldots,d_{v_t}\}$. An intervention sets exactly
$k_t$ of its parents to one and the rest to zero, then
records the selected node's binary response $y_t$.
With $\mathcal H_0=\varnothing$, the estimator uses
$\mathcal H_b$ to return $\widehat\alpha_{\mathcal V}$.
\end{definition}

The intervention budget is shared across target nodes.
Each trial yields a local response at the selected node,
and the resulting estimates form the graph-wide threshold vector
$\widehat\alpha_{\mathcal V}$.

\subsubsection{Local Observation Model}
For a target $v$, we denote $d=d_v$, $p=p_v$, and $A=\alpha_v$.
Let $K_i$ count active parents at the $i$th trial on $v$,
and let $Y_i$ be its observed state. Set
$H_t=((K_i,Y_i))_{i=1}^t$ for this local record, with
$H_0=\varnothing$. In $H_t$, the index $t$ counts trials on
this target only. We use $K$ and $Y$ for a generic local
count and response, and $k$ for a realized count. The
prior $\omega_0$ assigns probability
$\omega_0(a)=P(A=a)$ to threshold $a\in[d]$. Under the nominal
model, a new gate gives
\[
    P(Y_i=1\mid A=a,K_i=k,H_{i-1})=p\one\{k\ge a\}.
\]
Each trial supplies a local update for the selected target.

\subsubsection{Local Response Rates and Calibration}
We allow a stationary two-rate extension for local response noise. Let $\theta=(\ell,p)$, where $\ell$ is the below-quorum positive rate and $p$ is the eligible positive rate, with $0\le\ell<p\le1$. Conditional on $A=a$ and a chosen count $k$, the reply distribution is
\[
 Y\sim\Bern(\rho_\theta(k,a)),\qquad
 \rho_\theta(k,a)=\ell+(p-\ell)\one\{k\ge a\}.
\]
Here $\rho_\theta(k,a)$ is the probability of a positive
reply, with $\ell=0$ in the nominal model. The rates
$\theta=(\ell,p)$ are fixed within each run. When they are
unknown, the calibration record $C$ contains independent
intervention trials at $k=0$ and $k=d$, whose positive
rates are $\ell$ and $p$, respectively, for every $a$.
Thus $C$ informs the rates and leaves $\omega_0$ unchanged
conditional on $\theta$. Calibration and subsequent search
trials share the same budget.
Conditional on $\theta$, any random external rate bounds
must be independent of $A$ and the search replies. The robust
guarantee assumes that $\omega_0$ describes the evaluation
population. We use $P_\theta$ for probability at fixed rates
and $P_a$ and $\E_a$ for probability and expectation at $A=a$.
Appendix~\ref{app:unknown-parents} treats joint identifiability
under assignment-level interventions.

\subsubsection{Local Estimation and Confirmation}
For local selective recovery, let $b_{\mathrm{loc}}$ be the trial budget,
$b_{\mathrm{cal}}$ the number of trials at $K=0$ or $K=d$ used to estimate the
response rates, and $T$ the number of threshold-search trials. A policy $\pi$ selects queries and returns an estimate
$\widehat A\in[d]$ and a flag $F\in\{0,1\}$, with $F=1$
indicating confirmation\footnote{The flag $F=1$ indicates that the reported threshold estimate
$\widehat A$ passes the confirmation criterion.}. For a target conditional error
$\varepsilon$, we solve
\begin{align}
 \max_\pi\quad &P_\theta(F=1)\\
 \text{subject to}\quad
 &P_\theta(\widehat A\ne A,F=1)
   \le \varepsilon P_\theta(F=1),\nonumber\\
 &b_{\mathrm{cal}}+T\le b_{\mathrm{loc}}
   \quad\text{on every run}.\nonumber
\end{align}
Coverage is $P_\theta(F=1)$, and conditional error is
$P_\theta(\widehat A\ne A\mid F=1)$ when coverage is positive.
Exact recovery includes all estimates, regardless of $F$.
Theorem~\ref{prop:robust-rates} gives the guarantee for uncertain rates.

\subsection{Passive Recovery}
In passive recovery, we use observed node states to estimate
the graph-wide threshold vector.
\begin{definition}[Passive Recovery]\label{def:passive-recovery}
The learner observes all node states in each of $n$ independent
episodes. Let $X^{(i)}=(X_u^{(i)})_{u\in V}$ denote the
full state in episode $i$, with $X_v^{(i)}$ its entry for $v$.
Denote $K_v^{(i)}=\sum_{u\in\operatorname{Pa}(v)}X_u^{(i)}$
for its active parent count. Each target supplies the local
record $H_{v,n}=((K_v^{(i)},X_v^{(i)}))_{i=1}^{n}$.
The estimator uses these records to return
$\widehat\alpha_{\mathcal V}$.
\end{definition}

For a fixed target and fixed upstream model, let $m_k=P(K=k)$
be the passive count probability. The local count distribution
is common to candidates for the target's own threshold, and
the local response follows the nominal model above. Records
from different nodes in the same episode can be dependent.
The passive method uses MAP at each node under a uniform
local prior (Section~\ref{sec:passive-map-rule}).

\section{Two Recovery Methods}
\label{sec:algorithm}
\begin{figure*}[t]
\centering
\includegraphics[width=\textwidth]{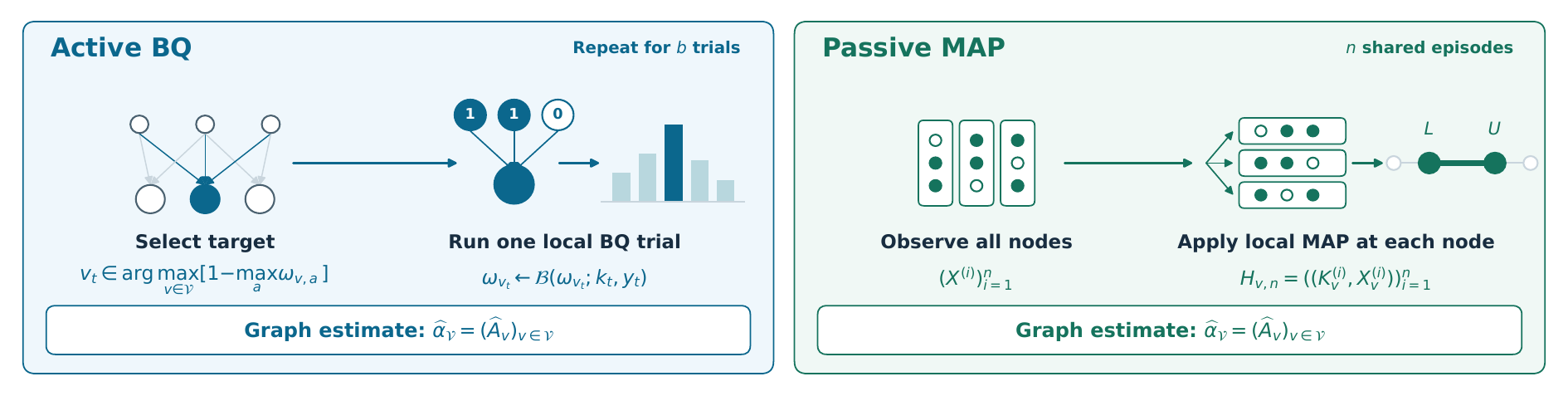}
\caption{Graph-wide recovery by active BQ (left) and passive MAP
(right). Active BQ selects target $v_t$, sets count $k_t$,
observes reply $y_t$, and updates only the target posterior
via $\mathcal B$. Passive MAP forms a local record $H_{v,n}$
for each node from the same $n$ full-state episodes.
Both methods assemble local estimates $\widehat A_v$ into
their own graph-wide vector.}
\label{fig:workflow}
\end{figure*}

In this section, we present two methods for graph-wide threshold
recovery (Figure~\ref{fig:workflow}). Active BQ selects interventions,
while passive MAP uses shared observations.

\subsection{Active Recovery with BQ}
\label{sec:adaptive-graph-bq}
An active trial can change the posterior of only its
selected target. Under independent threshold priors and the
nominal single-target protocol, the posterior for the full
threshold vector factors as
\[
 P(\alpha_{\mathcal V}=a_{\mathcal V}\mid\mathcal H_t)
   = \prod_{v\in\mathcal V}\omega_{v,a_v},
\]
where $a_{\mathcal V}=(a_v)_{v\in\mathcal V}$ is a candidate
vector, $\mathcal H_t$ is the record after $t$ trials, and
$\omega_{v,a}=P(\alpha_v=a\mid\mathcal H_t)$.
We also denote $A_v=\alpha_v$ for the threshold at target $v$. Its MAP success probability is the product
of the local MAP masses. BQ initializes each $\omega_v$ from
its prior $\omega_{v,0}$ and uses this decomposition to make
two decisions per trial.

\begin{algorithm}[t!]
\caption{Graph-Wide BQ with Adaptive Allocation}
\label{alg:adaptive-graph-bq}
\begin{algorithmic}[1]
\REQUIRE Targets $\mathcal V$, parent counts $d_v$, known gates
$p_v$, independent priors $\omega_{v,0}$, total budget $b$
\ENSURE Threshold vector $\widehat\alpha_{\mathcal V}$
\STATE Initialize every node posterior $\omega_v\gets\omega_{v,0}$
\FOR{$t=1,\ldots,b$}
    \STATE Compute $r_v\gets1-\max_{a\in[d_v]}\omega_{v,a}$ for each target
    \STATE Select $v_t$ with largest $r_v$, using a fixed tie order
    \STATE At $v_t$, choose the smallest maximizing count
    $k_t\in\arg\max_{1\le k<d_{v_t}}J_{p_{v_t}}(q_k(\omega_{v_t}))$
    \STATE Activate $k_t$ parents and observe the reply $y_t$
    \STATE Update $\omega_{v_t}$ by Eq.~\eqref{eq:bq-update}
\ENDFOR
\FOR{each target $v\in\mathcal V$}
    \STATE Let $\mathcal M_v$ be all thresholds with maximum posterior mass
    \STATE Set $\widehat A_v\gets\min\mathcal M_v$
\ENDFOR
\STATE \textbf{return} the vector $(\widehat A_v)_{v\in\mathcal V}$
\end{algorithmic}
\end{algorithm}

\subsubsection{Choosing a Target and a Count}
The node-selection rule allocates the next trial to the least
confident MAP estimate. Its posterior error probability is
\[
 r_v=1-\max_{a\in[d_v]}\omega_{v,a}.
\]
Selecting the largest $r_v$ sends the next trial to the node
with the least certain current estimate. This is the allocation
rule tested in Section~\ref{sec:exps}. The last-trial gain also
depends on the available counts and the gate rate
(Theorem~\ref{thm:adaptive-graph-allocation}).
At that node, $q_k(\omega_v)=\sum_{a\le k}\omega_{v,a}$ is the
posterior probability of reaching quorum at count $k$.
The reply is positive with probability $p_vq_k(\omega_v)$.
Given $A_v$, only candidates $a\le k$ contribute reply entropy,
and each contributes $h_2(p_v)$ bits. Subtracting conditional
entropy from reply entropy gives the score
\begin{equation}
 J_p(q)=h_2(pq)-q h_2(p),
 \label{eq:J}
\end{equation}
Here $h_2(q)=-q\log_2 q-(1-q)\log_2(1-q)$ is binary entropy
in bits. At node $v$, we use $p=p_v$ and $q=q_k(\omega_v)$. BQ selects the smallest count
maximizing the score over $1\le k<d_v$. Equal allocation
keeps this count-selection rule and fixes the trial quota
of each node in advance.

\subsubsection{Updating and Reading Out Thresholds}
Only the selected node's posterior changes after each reply.
For its threshold candidate $a$, denote $\ell_{k,y}(a)$ for
the likelihood of reply $y$ at count $k$. Its nominal values
are $\ell_{k,1}(a)=p\one\{a\le k\}$ and
$\ell_{k,0}(a)=1-p\one\{a\le k\}$. Then, Bayes' rule gives
\begin{equation}
 \omega^{+}_a=\frac{\omega_a\,\ell_{k,y}(a)}
 {\sum_{j\in[d]}\omega_j\,\ell_{k,y}(j)},
 \label{eq:bq-update}
\end{equation}
where $\omega_a$ is the current local mass at candidate $a$
and the denominator sums the unnormalized masses over
candidate thresholds $j$. We denote the resulting update
by $\omega^+=\mathcal B(\omega;k,y)$. A positive
reply eliminates candidates $a>k$. A zero leaves those masses
unchanged before normalization and multiplies the masses for
$a\le k$ by $1-p$. 

\paragraph{Reading the return value.}
After all $b$ trials, $\mathcal M_v$ contains the most probable
thresholds for node $v$. A node with tied candidates $3$ and $4$
contributes $\widehat A_v=3$. The return line collects exactly
one such estimate per target, in node order, to form the
graph-wide vector. The local decision-focused and confirmation
variants are detailed in Appendix~\ref{app:local-bq-algorithm}.

\subsection{Passive Recovery with MAP}
\label{sec:passive-map-rule}
The passive graph protocol observes all targets in each of
the same $n$ episodes. Algorithm~\ref{alg:passive-map}
forms a local record $H_{v,n}$ for each target and returns the
vector of local MAP estimates. The graph-wide results use
the largest MAP tie rule. The interval endpoints $L_v$ and
$U_v$ bound the MAP candidate set at node $v$. The set $Z_v$
collects the observed counts below $U_v$ at which the reply
was zero.

\begin{algorithm}[t!]
\caption{Graph-Wide Passive Recovery with MAP}
\label{alg:passive-map}
\begin{algorithmic}[1]
\REQUIRE Targets $\mathcal V$, parent sets $\operatorname{Pa}(v)$,
$n$ full-state episodes, and a fixed MAP tie rule
\ENSURE Threshold vector $\widehat\alpha_{\mathcal V}$
\FOR{each $v\in\mathcal V$}
    \STATE Form $H_{v,n}=((K_v^{(i)},X_v^{(i)}))_{i=1}^{n}$
    \STATE $U_v\gets\min(\{K_v^{(i)}:X_v^{(i)}=1\}\cup\{d_v\})$
    \STATE $Z_v\gets\{K_v^{(i)}:X_v^{(i)}=0,\ K_v^{(i)}<U_v\}$
          \COMMENT{Counts below $U_v$}
    \STATE $L_v\gets1+\max(Z_v\cup\{0\})$
    \STATE Set $\widehat A_v$ to $L_v$ or $U_v$ according to the tie rule
\ENDFOR
\STATE \textbf{return} $(\widehat A_v)_{v\in\mathcal V}$
\end{algorithmic}
\end{algorithm}

\subsubsection{Within-Node MAP Rule}
The observed count and response at $v$ constrain its threshold
in different ways. Let $S_v$ be the number of positive replies
and let
\[
 F_v(a)=\sum_{i=1}^n\one\{X_v^{(i)}=0,\ K_v^{(i)}\ge a\}
\]
count the zero replies that would have occurred at eligible
counts under candidate $a$. Conditional on the observed
parent states, the local likelihood is
\begin{equation}
 \mathcal L_v(a)=
 \one\{a\le U_v\}\,p_v^{S_v}(1-p_v)^{F_v(a)} .
 \label{eq:passive-local-likelihood}
\end{equation}
A positive reply rules out thresholds above its count, so
$U_v$ is the smallest positive-reply count, with $d_v$ as
the default. Within $[1,U_v]$, denoting the number of excess
eligible zeros by $F_v(a)-F_v(U_v)$ gives
\[
 F_v(a)-F_v(U_v)=
 \sum_{i=1}^n\one\{X_v^{(i)}=0,\ a\le K_v^{(i)}<U_v\}.
\]
This difference is zero exactly when $a\ge L_v$. Thus all
candidates in $[L_v,U_v]\cap\mathbb Z$ tie for MAP under the
uniform prior. For instance, if $d_v=6$ and the local pairs
are $(2,0),(4,1),(5,0)$, the MAP candidates are $3$ and $4$.
Largest MAP returns $4$ and smallest MAP returns $3$.

\subsubsection{Combining Local Estimates}
The full-state likelihood factors over nodes given each
episode's parent states. Its source-state factor is common
to all threshold vectors. With independent uniform priors,
the posterior is therefore proportional to
$\prod_{v\in\mathcal V}\mathcal L_v(a_v)$, and maximizing
each factor gives a graph-wide MAP vector. This factorization
uses the observed parent states and allows dependence between
node records within an episode. Theorem~\ref{thm:multi}
gives local accuracy, and Theorem~\ref{thm:graph-passive}
bounds the shared graph-wide episode budget.

\section{Threshold Recovery Guarantees}
\label{sec:theory}
We derive local information and estimation results for the
active and passive protocols, then use them to bound
graph-wide recovery. We use the nominal model and $0<p_v<1$
at each target.

\subsection{Active Recovery}
We connect the information in a local intervention to the trial budget for the whole graph.
\subsubsection{Node-Level Pairwise Information}
Theorem~\ref{thm:pair} identifies the counts that distinguish
two candidate thresholds and quantifies the active pairwise error.

\begin{theorem}[Active Pairwise Information and Error]
\label{thm:pair}
Suppose $a<a'$ in $[d]$. The separating counts are $\mathcal I_{a,a'}=\{a,\ldots,a'-1\}$. Let $N_{a,a'}$ count visits to these counts and $P_j^\pi$ be the stopped transcript distribution under threshold $j$ and policy $\pi$. With finite expected duration under $a'$, the Kullback--Leibler (KL) divergence is
\begin{equation}
 \mathrm{KL}(P_{a'}^\pi\Vert P_a^\pi)
 =\E_{a'}[N_{a,a'}]\log_2\frac1{1-p},
 \label{eq:kl}
\end{equation}
where $\E_{a'}$ takes expectation under $P_{a'}^\pi$. If each conditional error is at most $\delta\in(0,1/2)$, this divergence is at least the Bernoulli divergence $\mathrm{KL}(\Bern(1-\delta)\Vert\Bern(\delta))$. With equal priors, let $n$ denote the number of controlled
trials. If they all use separating counts, the Bayes error is $\tfrac12(1-p)^n$.
\end{theorem}
\begin{proof}
See Appendix~\ref{app:pair-main}.
\end{proof}
This result implies that adjacent thresholds differ at
a single count. Active recovery can target it directly when
the pair is specified and the intervention is feasible.
Local confirmation guarantees for nominal and uncertain
response rates appear in Appendix~\ref{app:confirmation-results}.

\subsubsection{Graph-Wide Trial Bounds and Allocation}
\label{sec:graph-recovery}
Let $\delta_{\mathrm G}\in(0,1/2)$ be the target probability
of making any threshold error. We use the single-target
interventions of Section~\ref{sec:graph-recovery-model}. 

\begin{theorem}[Graph-Wide Active Trial Bounds]
\label{thm:graph-recovery}
For per-target error tolerances $\delta_v>0$ with
$\sum_{v\in\mathcal V}\delta_v\le\delta_{\mathrm G}$,
let $s_v=\lceil\log_2 d_v\rceil$ be the binary-search depth bound. Repeated binary search,
declaring a positive comparison if any reply at the split
count is positive, achieves simultaneous recovery with
probability at least $1-\delta_{\mathrm G}$ with sufficient trial budget
\begin{equation}
 b_{\mathrm{act}}=
 \sum_{v\in\mathcal V}s_v
 \left\lceil
 \frac{\ln(s_v/\delta_v)}{-\ln(1-p_v)}
 \right\rceil
 \label{eq:graph-active-budget}
\end{equation}
active trials. Every active policy that uses at most $b$ intervention trials
on each run and worst-case graph error at most $\delta_{\mathrm G}$
must satisfy
\[
 b\ \ge\!
 \sum_{v\in\mathcal V}
 \frac{\mathrm{KL}\bigl(\Bern(1-\delta_{\mathrm G})
                 \Vert\Bern(\delta_{\mathrm G})\bigr)}
      {\log_2(1/(1-p_v))}.
\]
\end{theorem}
\begin{proof}
See Appendix~\ref{app:graph-recovery-proof}.
\end{proof}
With one target per intervention, the graph-wide budget bound
sums the local budgets. Given the same history, adaptive BQ
improves graph-wide recovery exactly when its final query has
a larger expected gain than the scheduled query.
Appendix~\ref{sec:graph-allocation-theory} gives the gain formula
and a sufficient condition for optimality.

\subsection{Passive Recovery}
We use local MAP errors to bound the number of shared observational episodes.
\subsubsection{Node-Level MAP Accuracy}
The next result gives the exact local MAP error. Appendix~\ref{app:passive-pair-result}
gives the corresponding two-candidate error.
 
\begin{theorem}[Exact MAP Recovery from Passive Counts]
\label{thm:multi}
Under a uniform prior, the MAP candidates after a supported transcript are $\{L,\ldots,U\}$, where
\begin{align*}
 U&=\min(\{K_t:Y_t=1\}\cup\{d\}),\\
 L&=1+\max(\{K_t:Y_t=0,\ K_t<U\}\cup\{0\}).
\end{align*}
For $n$ independent passive pairs with $m_a=P(K=a)$, the largest MAP estimate satisfies
\begin{equation}
 P_a(\widehat A=a)=
 \begin{cases}1-(1-pm_a)^n,&a<d,\\1,&a=d.\end{cases}
 \label{eq:multi-accuracy}
\end{equation}
Here $P_a$ conditions on the true threshold $A=a$. Both MAP tie rules have uniform-prior error $d^{-1}\sum_{a=1}^{d-1}(1-pm_a)^n$.
\end{theorem}
\begin{proof}
See Appendix~\ref{app:multi}.
\end{proof}
For the largest MAP and $a<d$, exact recovery requires a positive
reply at $K=a$. Smallest MAP uses the largest observed zero
below $U$ to set its estimate. The two rules have the same
average error under a uniform prior, but their accuracy at a
fixed threshold can differ substantially.

\subsubsection{Shared Episodes for Graph-Wide Recovery}
The graph receives all local records in parallel. The
required sample size depends on the least frequently
observed separating counts.

\begin{theorem}[Graph-Wide Passive Episode Bounds]
\label{thm:graph-passive}
Choose per-target error allowances $\delta_v>0$ with
$\sum_v\delta_v\le\delta_{\mathrm G}$. Let
$P_{\alpha_{\mathcal V}}$ denote probability at a fixed
threshold vector. Suppose $m_{v,a}>0$ lower bounds
$P_{\alpha_{\mathcal V}}(K_v=a)$ over admissible vectors with
$\alpha_v=a<d_v$. Let $m_v=\min_{1\le a<d_v}m_{v,a}$.
Applying largest MAP at each node to the same independent
episodes achieves graph recovery with probability at least
$1-\delta_{\mathrm G}$ with sufficient episode count
\begin{equation}
 n_{\mathrm{pas}}=
 \max_{v\in\mathcal V}
 \left\lceil
 \frac{\ln(1/\delta_v)}{-\ln(1-p_vm_v)}
 \right\rceil.
 \label{eq:graph-passive-budget}
\end{equation}
For any two admissible vectors differing only at $v$ by
$a<a'$, let $m=P(a\le K_v<a')$ be their common separating mass.
If $m>0$, every passive estimator with worst-case graph error
at most $\delta_{\mathrm G}$ needs at least
$\lceil\ln(1/(2\delta_{\mathrm G}))/[-\ln(1-p_vm)]\rceil$
episodes. If $m=0$, the two vectors induce identical
observational distributions.
\end{theorem}
\begin{proof}
See Appendix~\ref{app:graph-passive-proof}.
\end{proof}
Shared episodes make the
largest local requirement determine the sufficient graph
budget. A rare or missing count at one node can therefore
dominate the passive requirement.

\subsection{Threshold Recovery with Unknown Parents}
\label{sec:unknown-parent-recovery}
Finally, we replace known parent sets by a known candidate pool
and assignment-level access. The result separates a finite
active recovery guarantee from a passive nonidentifiability
case when input variation is restricted.

\begin{theorem}[Threshold Recovery with Unknown Parents]
\label{thm:unknown-parent-recovery}
Let $m=|V_0|$ be the number of candidate inputs, let
$S\subseteq V_0$ be the unknown nonempty parent set, and
suppose the nominal gate has $p\ge p_{\min}>0$ for a known
lower bound $p_{\min}<1$. For error tolerance
$\delta\in(0,1)$, an assignment-level active procedure
recovers $a$ with probability at least $1-\delta$ using at most
\[
 m\left\lceil
 \frac{\ln(m/\delta)}{-\ln(1-p_{\min})}
 \right\rceil
\]
trials, without knowing $S$ or $G$.
When $S$ is unknown, two DAGs with the same candidate pool
can yield identical full-state observational distributions
despite different thresholds. Any passive estimator then has
worst-case error at least $1/2$ on this pair.
\end{theorem}
\begin{proof}
See Appendix~\ref{app:unknown-parent-finite-proof}.
\end{proof}
For multiple designated targets, the active guarantee extends
by giving each target an error allowance with sum at most the
graph-wide tolerance and adding the local trial budgets.
The passive impossibility holds for the constructed distributions.
Disagreement patterns or known parent sets can restore
identifiability.

\section{Experiments}
\label{sec:exps}
We validate local recovery and confirmation, then compare
active trials and shared passive episodes on exact graph
recovery. Supplementary results vary the gate rate, count
distribution, and query schedule
(Appendix~\ref{app:extended-recovery-experiments}).

\begin{figure*}[t]
\centering\includegraphics[width=.87\textwidth]{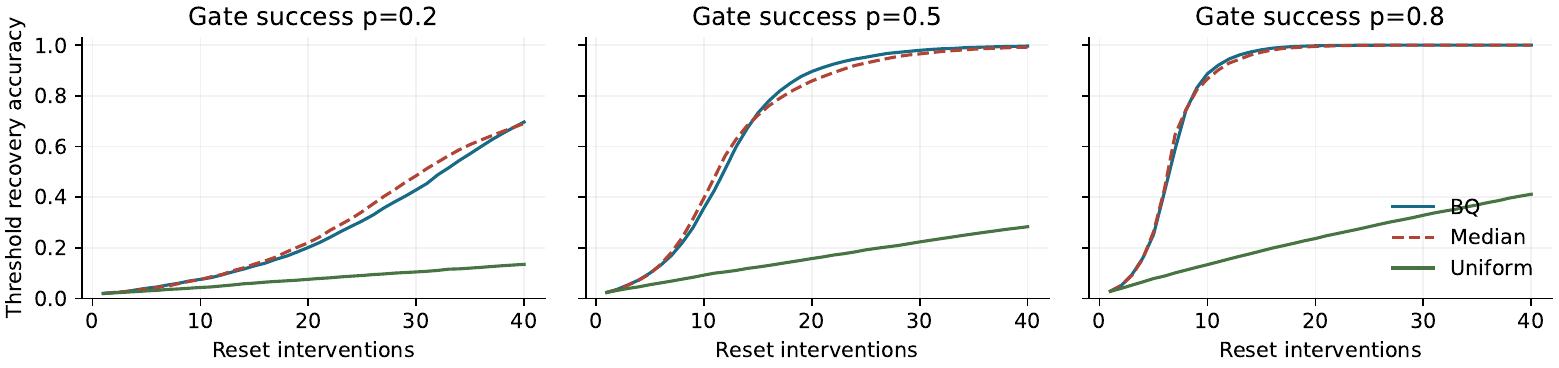}
\caption{Active recovery with $d=64$ under a uniform threshold prior and 16,000 seeded reset sequences per gate setting. Methods see the same true thresholds and use the same query budget. Median adapts posterior-median bisection \citep{waeber2013} to the one-sided update.}
\label{fig:curves}
\end{figure*}

\begin{figure*}[t]
\centering\includegraphics[width=.72\textwidth]{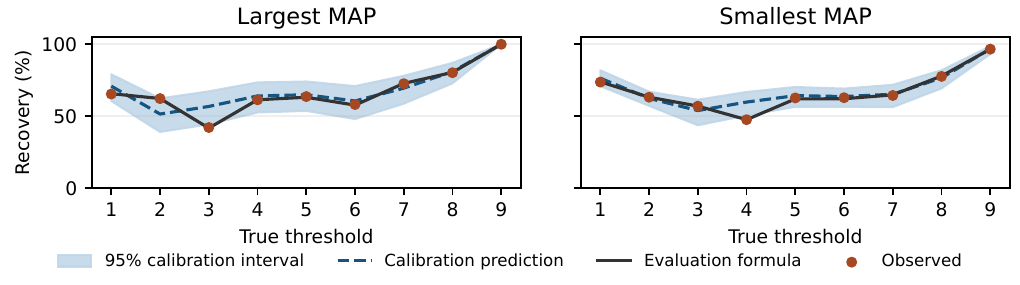}
\caption{Threshold-wise passive recovery after 24 observations. The solid line uses the evaluation count distribution and the dashed line uses separate calibration images. The band is a pointwise percentile bootstrap interval for the calibration prediction. Dots are measured on replay.}
\label{fig:r9-profile}
\end{figure*}

\subsection{Active Recovery}
We evaluate local BQ against published search rules and test
its graph-wide allocation under a shared budget.

\subsubsection{Node-Level Recovery and Confirmation}
We measure exact recovery at fixed trial budgets and check
coverage and error under the confirmation criterion.
Figure~\ref{fig:curves} compares BQ, posterior-median search,
and uniform query counts as the intervention budget increases.

\paragraph{Comparison with published search rules.}
Table~\ref{tab:r10} compares BQ and published baselines at
40 trials. All methods share 24,576 evaluation trajectories
per gate setting. Appendix Table~\ref{tab:r10-full} reports
the full budget sweep and Appendix~\ref{app:recent-baselines}
specifies the adaptations to the one-sided model. KG denotes
knowledge gradient, and MWU denotes multiplicative weights update.

\begin{table}[t]
\centering\small
\caption{Node-level recovery (\%) at 40 active trials.}
\label{tab:r10}
\setlength{\tabcolsep}{3pt}
\begin{tabular}{@{}p{.51\columnwidth}rrr@{}}
\toprule
Method & $p=.2$ & $p=.5$ & $p=.8$ \\
\midrule
BQ & \textbf{71.18} & \textbf{99.72} & \textbf{100.00} \\
ECED \citep{chen2017eced} & 64.97 & 98.67 & \textbf{100.00} \\
Median \citep{waeber2013} & 68.97 & 99.24 & \textbf{100.00} \\
KG-small \citep{frazier2008kg} & 36.04 & 59.33 & 62.77 \\
KG-large \citep{frazier2008kg} & 14.15 & 32.99 & 51.44 \\
BayesLearn \citep{gretta2024} & 62.77 & 97.23 & 99.89 \\
Randomized MWU \citep{dereniowski2025} & 66.39 & 98.81 & 99.99 \\
\bottomrule
\end{tabular}
\end{table}

Adaptive confirmation attains $25.78\%$ coverage at $5.56\%$
conditional error, compared with $5.97\%$ coverage for
symmetric confirmation (Theorem~\ref{prop:conditional-reserve}
and Appendix Table~\ref{tab:selective}). With uncertain rates
and an externally supplied rate interval, first-passage BQ
confirms $2.98\%$ of runs, with 18 errors among 358 confirmations
and a one-sided 95\% error upper limit of $7.36\%$
(Theorem~\ref{prop:robust-rates} and Appendix
Table~\ref{tab:horizon-robust}).

\subsubsection{Graph-Wide Recovery at Matched Budgets}
\label{sec:graph-experiments}
We compare trial allocation on graphs of independent stars.
Each target has $d=8$ independent Bernoulli$(.5)$ parents,
threshold uniform on $[8]$, and gate success $p=.5$.
For 16 targets, equal and adaptive BQ use the same within-node
rule and paired threshold vectors and gate draws across
12,000 graphs. Passive MAP estimates every threshold from
the same numerical budget $b$: one active trial observes one target,
whereas one passive episode observes all targets.
\newcommand{\GraphBQAllocationRows}{%
48 & 0.00 & 0.00 & 9.77 & 0 / 0 \\
96 & 0.47 & 1.70 & 39.59 & 175 / 28 \\
192 & 53.00 & 89.01 & 82.22 & 4420 / 99 \\
384 & 99.26 & 100.00 & 99.06 & 89 / 0 \\
}

\begin{table}[t]
\centering\small
\caption{Exact graph recovery rates (percent) for 16 targets.
Both BQ policies are evaluated on paired draws. Passive MAP
is computed exactly. Gains and losses compare adaptive with
equal allocation by counting graphs recovered by only one
of the two BQ policies.}
\label{tab:graph-bq-allocation}
\setlength{\tabcolsep}{3pt}
\begin{tabular}{@{}rrrrr@{}}
\toprule
 & \multicolumn{2}{c}{BQ allocation} & & \\
\cmidrule(lr){2-3}
Budget & Equal & Adaptive & Passive MAP & Gains / losses \\
\midrule
\GraphBQAllocationRows
\bottomrule
\end{tabular}
\end{table}
At $b=192$ trials or episodes, adaptive BQ recovers $89.01\%$
of graphs, compared with $53.00\%$ under equal allocation, $21.79\%$ for repeated binary search,
and $82.22\%$ for passive MAP (Table~\ref{tab:graph-bq-allocation}).
At budget 96, passive MAP leads at $39.59\%$.
These results concern the full budget.
Appendix~\ref{sec:graph-allocation-theory} analyzes the last
trial. The repeated binary-search comparison and the
four-target experiment are in Appendix Table~\ref{tab:graph-bq}.

\paragraph{Common-prefix validation of the last trial.}
On 12,000 independent-star graphs, we hold 191 equal-allocation
trials fixed. The three final actions are scheduled BQ,
posterior-risk BQ, and the node and count maximizing the gain
in Theorem~\ref{thm:adaptive-graph-allocation}. Their predicted
success rates are $52.95\%$, $57.61\%$, and $57.85\%$,
versus observed rates of $53.03\%$, $57.56\%$, and $57.57\%$.
Posterior-risk BQ attains the maximum predicted gain on all
1,722 histories satisfying the sufficient condition in Theorem~\ref{thm:adaptive-graph-allocation}
(Appendix Table~\ref{tab:last-trial-validation}).

\subsection{Passive Recovery}
We test the local passive formulas on image-derived counts
and compare the cost of whole-graph recovery across protocols.

\subsubsection{Node-Level Validation}
Handwritten-image votes supply the observed counts, and
simulated gates supply target replies. With 24 observations,
the pair $(4,5)$ has replay error $19.32\%$, versus $19.30\%$
from the pairwise formula in Appendix~\ref{app:passive-pair-result}. Mean MAP recovery is
$67.29\%$ in replay and $67.23\%$ under the evaluation-law
formula of Theorem~\ref{thm:multi}. At $A=4$, largest and
smallest MAP recover $61.37\%$ and $47.57\%$, respectively
(Figure~\ref{fig:r9-profile}).
In the 64-candidate comparison at $p=.5$ and 40 observations,
BQ recovers $99.64\%$ in simulation and passive MAP has
$27.72\%$ exact recovery under uniform counts
(Appendix Table~\ref{tab:full-candidate-recovery}).

\subsubsection{Graph-Wide Episode Requirements}
We compare the sufficient budgets in
Theorems~\ref{thm:graph-recovery} and~\ref{thm:graph-passive}
with exact success calculations on independent stars.
For four targets and a 95\% worst-case success target,
passive MAP needs 33 episodes at degree four and 278 at
degree eight. Repeated active binary search needs 64 and
96 single-target trials, respectively. The full grid is in
Appendix Table~\ref{tab:graph-recovery}. Equal episode and
trial counts can have different acquisition costs.

\paragraph{Shared observations in a two-layer DAG.}
We retain 16 targets of degree eight. Each downstream target
shares four upstream parents and has four private sources.
At 192 trials or episodes, adaptive BQ recovers $88.81\%$ of
graphs, equal allocation recovers $53.11\%$, and passive MAP
recovers $31.68\%$, compared with $82.22\%$ passive recovery
on independent stars. Within the layered passive runs, all
upstream thresholds are correct in $91.02\%$ of graphs and
all downstream thresholds in $34.60\%$. This setting allows
dependent node errors under shared observations, as in
Theorem~\ref{thm:graph-passive}. Table~\ref{tab:layered-graph-validation}
shows the budget sweep and separates upstream from downstream recovery.

\begin{table}[t]
\centering
\caption{Recovery (\%) on 12,000 layered graphs.
Up and Down require all eight passive
estimates in that layer to be correct.}
\label{tab:layered-graph-validation}
\setlength{\tabcolsep}{2.5pt}
\begin{tabular}{@{}rrrrrr@{}}
\toprule
 & \multicolumn{2}{c}{Active graph} & \multicolumn{3}{c}{Passive MAP} \\
\cmidrule(lr){2-3}\cmidrule(l){4-6}
Budget & Equal & Adaptive & Graph & Up & Down \\
\midrule
48  & 0.00  & 0.00   & 4.13  & 31.29 & 13.37 \\
96  & 0.46  & 1.78   & 15.13 & 63.25 & 24.00 \\
192 & 53.11 & 88.81  & 31.68 & 91.02 & 34.60 \\
384 & 99.22 & 100.00 & 45.42 & 99.52 & 45.55 \\
\bottomrule
\end{tabular}
\end{table}

\section{Conclusion and Limitation}
We studied graph-wide threshold recovery in stochastic cascades,
derived active and passive budget bounds, and developed BQ to
allocate interventions across targets. On the tested graphs,
adaptive BQ improved joint recovery over equal allocation, and
a matched-prefix experiment supported its predicted final-trial
gain. Passive MAP benefited from shared episodes when separating
counts were frequent. We also analyzed recovery with unknown parents.
The graph experiments used known DAGs, direct local readout, and
simulated responses. Robust confirmation relied on external rate
bounds. Validation on deployed systems and recovery under restricted
interventions remained open.
\bibliography{references}
\bibliographystyle{icml2027}
\clearpage
\onecolumn
\appendix
\section{Proofs of the Main Recovery Guarantees}
\subsection{Proof of Theorem~\ref{thm:pair}}
\label{app:pair-main}
Denote a realized record of length $T$ by $h=((k_t,y_t))_{t=1}^{T}$ and its first $t-1$ entries by $h_{t-1}$. Let $\lambda_t(k_t\mid h_{t-1})$ be the policy probability of choosing count $k_t$ given the observed history. The transcript probability under candidate $j$ factors into action probabilities, reply probabilities, and a stopping factor. On the support of $P_{a'}^\pi$, the ratios of action and stopping factors equal one. Outside $\mathcal I_{a,a'}$, the reply probabilities under the two candidates coincide. Inside the interval, the higher threshold gives a zero reply almost surely and the lower threshold gives zero with probability $1-p$. Denote the ratio of the two transcript probabilities by $dP_{a'}^\pi/dP_a^\pi$. Then
\begin{align}
 \log_2\frac{dP_{a'}^\pi}{dP_a^\pi}(h)
 &=\sum_{t=1}^{T}\one\{k_t\in\mathcal I_{a,a'}\}
      \log_2\frac{1}{1-p}\\
 &=N_{a,a'}(h)\log_2\frac{1}{1-p}.
\end{align}
Taking expectation gives \eqref{eq:kl}. Let $u=P_{a'}^\pi(\widehat A=a')$ and $v=P_a^\pi(\widehat A=a')$. Processing the transcript into this indicator gives lower bound
\[
 \mathrm{KL}(P_{a'}^\pi\Vert P_a^\pi)\ge \mathrm{KL}(\Bern(u)\Vert\Bern(v))
 \ge \mathrm{KL}(\Bern(1-\delta)\Vert\Bern(\delta)),
\]
since $u\ge1-\delta$, $v\le\delta$, and Bernoulli KL increases in its first argument and decreases in its second when $u>v$.
Let $E^*$ denote the minimum Bayes error under equal priors.
Summing the smaller joint mass over all stopped records gives
\[
 E^*=\tfrac12\sum_h \min\{P_a^\pi(h),P_{a'}^\pi(h)\}
     =\tfrac12\E_{a'}[(1-p)^{N_{a,a'}}].
\]
The second equality follows from the likelihood ratio above on
the support of $P_{a'}^\pi$ and zero overlap elsewhere.
With $n$ separating trials, $N_{a,a'}=n$ almost surely under
$a'$, yielding $E^*=\tfrac12(1-p)^n$.

\subsection{Proof of Theorem~\ref{thm:graph-recovery}}
\label{app:graph-recovery-proof}

\subsubsection{Active upper bound (Theorem~\ref{thm:graph-recovery})}
Let $r_v$ be the number of repeated trials per split at node $v$. At a split count $k$, classify $\alpha_v\le k$ if any of
$r_v$ replies is positive. Conditional on an error-free
prefix, the error probability is zero for $\alpha_v>k$
and $(1-p_v)^{r_v}$ for $\alpha_v\le k$. If $E_v$ is
the event of a wrong final estimate at node $v$, summing
over the position of the first wrong split yields
\[
 P(E_v)\le
 \sum_{j=1}^{s_v} P(\text{first wrong split at }j)
 \le s_v(1-p_v)^{r_v}.
\]
Set $r_v=\left\lceil
\ln(s_v/\delta_v)/[-\ln(1-p_v)]\right\rceil$.
Then
\begin{align*}
 P(\widehat\alpha_{\mathcal V}\ne\alpha_{\mathcal V})
 &\le \sum_{v\in\mathcal V}P(E_v)
 \le\sum_{v\in\mathcal V}\delta_v
 \le\delta_{\mathrm G},\\
 b_{\mathrm{act}}&=\sum_{v\in\mathcal V}s_v r_v .
\end{align*}

\subsubsection{Active lower bound}
Let $P_0$ be the transcript distribution when all thresholds
are $d_v$ and $P_v$ the distribution when only node $v$ changes
to $d_v-1$. Denote by
$N_v=\sum_t\one\{v_t=v,\ k_t=d_v-1\}$ the number of trials at the separating count of node $v$.
The conditional action probabilities cancel between the two transcript likelihoods, so
applying the pairwise identity \eqref{eq:kl} to this
single-node difference gives
\[
 \mathrm{KL}(P_0\Vert P_v)
 =\E_0[N_v]\log_2\!\frac{1}{1-p_v}.
\]
Here $\E_0$ denotes expectation under $P_0$. Let $D_0$ be the event of returning the reference vector.
Then $P_0(D_0)\ge1-\delta_{\mathrm G}$ and
$P_v(D_0)\le\delta_{\mathrm G}$. Data processing implies
$\mathrm{KL}(P_0\Vert P_v)\ge D_\star$, where
$D_\star=\mathrm{KL}(\Bern(1-\delta_{\mathrm G})
\Vert\Bern(\delta_{\mathrm G}))$. Distinct $N_v$ count
disjoint trials, hence
\[
 b\ge\sum_{v\in\mathcal V}\E_0[N_v]
   \ge D_\star\sum_{v\in\mathcal V}
            \frac{1}{\log_2(1/(1-p_v))}.
\]

\subsection{Proof of Theorem~\ref{thm:multi}}
\label{app:multi}
For a realized record $h=((k_t,y_t))_{t=1}^n$, let $s=\sum_t y_t$ be the number of positive replies and let
$F(j)=\sum_t\mathbf 1\{y_t=0,\ k_t\ge j\}$ count zero replies at counts that meet candidate threshold $j$. The passive count-law factors are common to all thresholds. For adaptive resets the query kernels also cancel because each policy uses the same action law given a specified history. Denote that common factor by $\lambda_t(k_t\mid h_{t-1})$. In the passive case it equals $m_{k_t}$. The transcript likelihood $\mathcal L_j(h)=P_j(H_n=h)$ factors as
\begin{align}
 \mathcal L_j(h)
 &=\prod_{t=1}^n \lambda_t(k_t\mid h_{t-1})
    P_j(Y_t=y_t\mid K_t=k_t)\\
 &=\left[\prod_{t=1}^n\lambda_t(k_t\mid h_{t-1})\right]
    \mathbf 1\{j\le U\}p^s(1-p)^{F(j)} .
\end{align}
Thus Bayes' rule with the uniform prior gives
\begin{equation}
 P(A=j\mid h)=
 \frac{\mathbf 1\{j\le U\}p^s(1-p)^{F(j)}}
 {\sum_{i=1}^{U}p^s(1-p)^{F(i)}}.
 \label{eq:multi-posterior}
\end{equation}
Indeed, a positive reply rules out $j>k_t$ and contributes $p$ otherwise. A zero reply contributes $1-p$ at $k_t\ge j$ and one otherwise. For viable $j$,
\[
 F(j)-F(U)=\sum_t\mathbf 1\{y_t=0,\ j\le k_t<U\}.
\]
This sum vanishes exactly for $L\le j\le U$. All such $j$ attain the maximum because $0<1-p<1$.

Under $P_a$ any positive count is at least $a$, so $U\ge a$. For $a<d$,
\begin{align}
 \{U=a\}&=\bigcup_{t=1}^{n}\{K_t=a,Y_t=1\},\\
 P_a(U>a)&=\prod_{t=1}^n P_a((K_t,Y_t)\ne(a,1))
            =(1-pm_a)^n.
\end{align}
For $a=d$, the sentinel and all positive counts equal $d$. Averaging the resulting errors over the prior proves the claim for largest MAP. The conditional error for every MAP choice equals $1-\max_j P(A=j\mid h)$, so averaging gives the same Bayes error for smallest MAP.

\subsection{Proof of Theorem~\ref{thm:graph-passive}}
\label{app:graph-passive-proof}
\subsubsection{Passive upper bound (Theorem~\ref{thm:graph-passive})}
Fix the true vector. The local pairs are independent over
episodes. Let $E_v$ be a node error under largest MAP.
Theorem~\ref{thm:multi} gives
\[
 P_{\alpha_{\mathcal V}}(E_v)=
 \begin{cases}
 (1-p_vP_{\alpha_{\mathcal V}}(K_v=\alpha_v))^n,&\alpha_v<d_v,\\
 0,&\alpha_v=d_v.
 \end{cases}
\]
Under the mass bounds, a union bound over targets gives
$P_{\alpha_{\mathcal V}}(\bigcup_v E_v)
\le\sum_v(1-p_vm_v)^n\le\sum_v\delta_v$
whenever $n$ satisfies \eqref{eq:graph-passive-budget}.
This argument allows dependence between nodes within an episode.

\subsubsection{Passive lower bound}
Consider two vectors that differ only by $\alpha_v=a$
or $a'$ with $a<a'$. For a single full-state observation
$x$, the probability factors as
\[
 P_{\alpha_{\mathcal V}}(X=x)
 =P(X_{\mathrm{src}}=x_{\mathrm{src}})
  \prod_{w:\,d_w>0}
     P_{\alpha_w}(X_w=x_w\mid X_{\operatorname{Pa}(w)}=x_{\operatorname{Pa}(w)}),
\]
where $\mathrm{src}$ denotes the source set, $x_{\mathrm{src}}$ is its observed state vector, and $\operatorname{Pa}(w)$ denotes the parents of node $w$. Only the
factor for $v$ differs for a fixed observation. The parent
count distribution is common to both hypotheses because
the parents are upstream of $v$. Let $N$ count the episodes
with $a\le K_v<a'$, and let $m$ be the probability of that event in one episode. A positive at $v$ in any of those
episodes rules out $a'$. On the support of the higher
threshold, the likelihood ratio of the lower to the higher
threshold is $(1-p_v)^N$. Thus the equal-prior Bayes error is
\[
 \tfrac12\E_{a'}[(1-p_v)^N]=\tfrac12(1-p_vm)^n,
 \qquad N\sim\operatorname{Bin}(n,m).
\]
Any estimator with worst-case graph error at most
$\delta_{\mathrm G}$ yields a pairwise test with error at
most $\delta_{\mathrm G}$. For $m>0$,
\[
 \tfrac12(1-p_vm)^n\le\delta_{\mathrm G}
 \quad\Longrightarrow\quad
 n\ge\left\lceil
 \frac{\ln(1/(2\delta_{\mathrm G}))}{-\ln(1-p_vm)}
 \right\rceil.
\] If $m=0$, the likelihood ratio is one
almost surely and the two laws coincide.

\subsection{Proof of Theorem~\ref{thm:unknown-parent-recovery}}
\label{app:unknown-parent-finite-proof}
Let $r$ be the number of trials per deletion test. Set $r=\lceil\ln(m/\delta)/[-\ln(1-p_{\min})]\rceil$.
Start with $X=V_0$ and visit each candidate input once.
For each visited $j$, test $X\setminus\{j\}$ in $r$ fresh
trials. Delete $j$ if any reply is positive. After all
candidates have been visited, return $|X|$.

A test on an ineligible assignment has no positive reply.
For any eligible assignment, even when chosen adaptively,
\[
 P(\text{all replies zero}\mid X,j,\text{past})
 =(1-p)^r\le (1-p_{\min})^r\le \delta/m .
\]
Let $\mathcal E_i$ be the event that deletion test $i$
misclassifies eligibility. The conditional bound above yields
\[
 P\!\left(\bigcup_{i=1}^m\mathcal E_i\right)
 \le\sum_{i=1}^m P(\mathcal E_i)\le\delta.
\]
On the complement of this event, the retained set $X_\star$
is eligible. Since every tested deletion that failed remains
ineligible as the set shrinks, $X_\star$ satisfies
\[
 |X_\star\cap S|\ge a,\qquad
 |(X_\star\setminus\{j\})\cap S|<a\quad(j\in X_\star).
\]
The second inequality forces each $j\in X_\star$ to belong to $S$.
For such $j$ it gives $|X_\star|-1<a$. Hence $|X_\star|=a$,
using at most $mr$ intervention trials.

For the passive claim, take two source inputs $X_1=X_2=Z$
with $Z\sim\Bern(1/2)$. In one graph, the target has
$S=\{1\}$ and $a=1$. In the other it has $S=\{1,2\}$ and
$a=2$. With the same independent gate $B\sim\Bern(p)$,
both graphs give identical full-state triples
\[
 (X_1,X_2,Y)=(Z,Z,BZ)
\]
in every episode. Under the common observation law, the
distribution of $\widehat A$ is common to both graphs. If $Q$
denotes this distribution, their maximum estimation error obeys
\[
 \max\{1-Q(\widehat A=1),1-Q(\widehat A=2)\}
 \ge 1-\tfrac12[Q(\widehat A=1)+Q(\widehat A=2)]
 \ge \tfrac12.
\]

\section{Additional Recovery Results}
\subsection{Exact Threshold-Wise Accuracy of Smallest MAP}
For $u\in\{a,\ldots,d\}$, the event $\{L=a,U=u\}$ excludes all counts in $[a,u)$. A positive reply there forces $U<u$, while a negative reply there forces $L>a$ if $U=u$. When $a>1$ the event also requires a draw at $a-1$, where the reply is always zero. When $u<d$ it requires a positive reply at $u$. These conditions suffice: all remaining draws preserve $L=a$ and $U=u$, with the sentinel supplying $U=d$.

Let $M_{a,u}=\sum_{k=a}^{u-1}m_k$. Let $\mathcal R_{a,u}$ be the list of required event probabilities, with entry $m_{a-1}$ when $a>1$ and entry $pm_u$ when $u<d$. The required draw events and the excluded interval are disjoint. Let $E$ be the event that no draw enters $[a,u)$, and let $H_i$ be the event that required category $i$ is absent from the transcript. Then the event of interest has indicator
\[
 \mathbf 1_E\prod_i(1-\mathbf 1_{H_i})
 =\sum_S(-1)^{|S|}\mathbf 1_{E\cap\bigcap_{i\in S} H_i}.
\]
For fixed $S$, the excluded categories are disjoint per draw, so the probability on the right is the $n$th power of their complementary mass. It follows that
\begin{align}
 P_a(L=a,U=u)&=\sum_{S\subseteq\mathcal R_{a,u}}(-1)^{|S|}
       \left(1-M_{a,u}-\sum_{r\in S}r\right)^n,\\
 P_a(L=a)&=\sum_{u=a}^{d}P_a(L=a,U=u).
 \label{eq:smallest-accuracy}
\end{align}
The subsets select list positions even if two entries have equal probability. For $a=d$, only $u=d$ contributes and the accuracy reduces to $1-(1-m_{d-1})^n$.

\subsection{Additional Passive Pairwise Result}
\label{app:passive-pair-result}
\begin{theorem}[Passive Pairwise Error]
\label{thm:passive-pair}
Suppose $a<a'$ with equal priors. For $n$ independent passive
pairs, the exact Bayes error is
\begin{equation}
 \tfrac12(1-pm_{a,a'})^n,\qquad m_{a,a'}=P(a\le K<a').
 \label{eq:pair-passive}
\end{equation}
\end{theorem}
\begin{proof}
Conditional on the passive counts, the equal-prior error is
$\tfrac12(1-p)^N$ by the likelihood calculation in
Appendix~\ref{app:pair-main}, since count probabilities are common
to both candidates and $N$ counts separating observations.
Under passive sampling $N\sim\operatorname{Bin}(n,m_{a,a'})$, and
\[
 \tfrac12\E[(1-p)^N]
 =\tfrac12\sum_{j=0}^{n}\binom{n}{j}
 m_{a,a'}^j(1-m_{a,a'})^{n-j}(1-p)^j
 =\tfrac12(1-pm_{a,a'})^n .
\]
\end{proof}
Passive recovery needs more
observations when separating counts are rare. A pair with
zero separating mass is observationally indistinguishable.

\subsection{Adaptive Node Allocation for the Final Trial}
\label{sec:graph-allocation-theory}
We analyze the graph-wide MAP decision with one active trial
remaining. Assume independent threshold priors, known nominal
rates, and the single-target intervention protocol of
Section~\ref{sec:graph-recovery}. Given the current history,
let $c_v=\max_a\omega_{v,a}$ be the MAP probability at node $v$
and let $W=\prod_{v\in\mathcal V}c_v$ be the current graph
MAP probability. At node $v$ and count $k$, define
$L_{v,k}=\max_{a\le k}\omega_{v,a}$ and
$R_{v,k}=\max_{a>k}\omega_{v,a}$.

\begin{theorem}[One-Step Gain for Graph-Wide MAP]
\label{thm:adaptive-graph-allocation}
If the last trial queries node $v$ at count $k$, the expected
increase in the probability of exact graph recovery is $WG(v,k)$ where 
\begin{equation}
 G(v,k)=\frac{M_v(k)}{c_v}-1.
 \label{eq:graph-allocation-gain}
\end{equation}
Here $G(v,k)$ is the relative gain in conditional graph-wide
success, and $
M_v(k)=p_vL_{v,k}+\max\{(1-p_v)L_{v,k},R_{v,k}\}
$
is the expected local MAP probability after one query.
BQ's final query $(v,k_v)$ improves on the scheduled query
$(u,k_u)$ exactly when $G(v,k_v)>G(u,k_u)$.
The gain satisfies $G(v,k)\le p_v(1-c_v)/c_v$. With common
rates, if the least-confident node has exactly two
positive-mass candidates and the larger is a MAP candidate,
BQ attains this bound by separating them and is optimal
for the final trial.
\end{theorem}
\begin{proof}
See Appendix~\ref{app:graph-allocation-proof}.
\end{proof}
The gain depends on MAP confidence, the gate rate, and the
candidates separated. After a common prefix, reallocating the
final trial improves average graph recovery if the gain is
never smaller and is strictly larger with positive probability.
Section~\ref{sec:graph-experiments} evaluates multiple reallocations.

\subsection{Proof of Theorem~\ref{thm:adaptive-graph-allocation}}
\label{app:graph-allocation-proof}
Along a realized active history, each action probability is
determined by the observed prefix and factors out of the
posterior over threshold vectors. Each reply likelihood depends
only on the selected node's threshold. Independent priors
therefore give a product posterior even under adaptive
target selection:
\[
 P(\alpha_{\mathcal V}\mid\mathcal H_t)
 =\prod_{v\in\mathcal V}\omega_{v,\alpha_v}.
\]
Taking the largest term over each coordinate yields
$W=\prod_v c_v$.

For a trial at $(v,k)$, the largest unnormalized posterior
mass for a positive reply is $p_vL_{v,k}$. For a zero reply it
is $\max\{(1-p_v)L_{v,k},R_{v,k}\}$. Averaging the updated
local MAP probability over the two replies cancels the
normalizing constants and gives $M_v(k)$. All other local
posteriors stay fixed, so
\begin{align*}
 \E[W^+\mid\mathcal H_t,v,k]
 &=\left(\prod_{u\ne v} c_u\right)
   \left[p_vL_{v,k}+\max\{(1-p_v)L_{v,k},R_{v,k}\}\right]\\
 &=\frac{W}{c_v}M_v(k).
\end{align*}
Here $W^+$ denotes the graph MAP probability after the reply.
Subtracting $W$ gives Eq.~\eqref{eq:graph-allocation-gain}.

Denote the two maximum posterior masses by $L=L_{v,k}$ and $R=R_{v,k}$, the local MAP probability by $c=c_v$, and the gate rate by $p=p_v$.
If $R=c$, then $M_v(k)-c=pL$ and $L\le1-c$. Otherwise
$L=c$, and $M_v(k)-c=\max\{0,R-(1-p)c\}\le pR$ because
$R\le c$. Again $R\le1-c$. If the posterior has two
positive-mass candidates and the larger one is a MAP
candidate, any count separating the pair has $R=c$ and
$L=1-c$. Such a count has strictly positive information gain,
whereas counts outside the separation interval have zero
gain. Hence BQ separates the pair and reaches the bound.
For common $p$, $p(1-c)/c$ decreases with $c$, so no other
node can achieve a larger gain than the selected
least-confident node in this case.

\section{Information Limits for Active Search}
\label{app:capacity-support}

Note that channel capacity bounds the total information across adaptive resets.

\begin{theorem}[Capacity and Adaptive Converse]
\label{thm:capacity}
Denote mutual information in bits by $I$ and the posterior probability of eligibility by $q$. For $0<p\le1$, a query obtains exactly $\J(q)$ bits in conditional mutual information. Let $C(p)$ be the capacity and $q_p^*$ its maximizing input probability. Then
\begin{equation}
 C(p)=\log_2(1+2^{-\Hb(p)/p}),\qquad
 q_p^*=\frac{1}{p(1+2^{\Hb(p)/p})}.
 \label{eq:capacity}
\end{equation}
Let $T$ be the reset count, $H_T$ the stopped transcript, and $\E[\cdot]$ expectation. If $\E[T]<\infty$, $I(A;H_T)\le C(p)\E[T]$. If $A$ is uniform on $[d]$, $d\ge2$, and the estimator has error at most $\delta\le 1-1/d$, then
\begin{equation}
 \E[T]\ge
 \frac{\log_2 d-\Hb(\delta)-\delta\log_2(d-1)}{C(p)}.
 \label{eq:fano}
\end{equation}
If a query at count $k$ costs $c(k)>0$ and total cost is at most $b$ on every run, $I(A;H_T)\le b\max_k C(p)/c(k)$.
\end{theorem}

For $p=1$, $q_p^*=1/2$ and the comparison is noiseless. For $p\downarrow0$, $q_p^*\to 1/e$ and $C(p)\sim p/(e\ln 2)$. Thus the capacity scale for a diffuse prior is $p^{-1}\log d$. This is a converse. A discrete posterior provides only $d-1$ CDF values, and the nearest available split may differ substantially from the unconstrained maximizer. In particular the query count $k$ and the split probability $q$ are different quantities.

\subsection{Proof of Theorem~\ref{thm:capacity}}
Condition on the history and action. The reply is Bernoulli with mean $pq$. Under the threshold value it is either deterministic zero or Bernoulli with mean $p$. Subtracting conditional entropy from reply entropy gives \eqref{eq:J}. On the open interval,
\[
 J_p'(q)=p\log_2 \frac{1-pq}{pq}-\Hb(p),\qquad
 J_p''(q)=-\frac{p^2}{\ln(2)(pq)(1-pq)}<0.
\]
The optimum is interior because for $p>0$ the two induced reply laws differ and mixing them with $0<q<1$ produces strictly positive information, while $J_p(0)=J_p(1)=0$. Solving $J_p'(q)=0$ yields $pq^*=1/(1+2^{\Hb(p)/p})$. Substituting and using $\Hb(x)=\log_2(1+z)-x\log_2 z$ at $x=z/(1+z)$ with $z=2^{-\Hb(p)/p}$ gives \eqref{eq:capacity}. Finally,
\[
 2^{-\Hb(p)/p}=p(1-p)^{(1-p)/p}\sim p/e
\]
as $p$ tends to zero, establishing the low-gate asymptotics for both $C(p)$ and the optimal split.

Include the policy's independent randomization in the transcript and pad it with a deterministic null marker after stopping. The next action and the event of continuing are determined given the padded past and this randomization. The chain rule then bounds the $t$-th information increment by $C(p)P(T\ge t)$. Sum to a finite horizon and pass to the full transcript by convergence of conditional entropy for a finite-valued $A$. Since $\sum_{t\ge1}P(T\ge t)=\E[T]$, the stated adaptive capacity bound follows. For a price budget, each conditional information increment is at most $c(K_t)\max_k C(p)/c(k)$ if the query runs, and zero otherwise. Summing costs gives the budget bound. Fano's inequality in its finite-alphabet form gives $H(A\mid H_T)\le \Hb(\delta)+\delta\log_2(d-1)$, which yields \eqref{eq:fano} for a uniform prior.

\section{Supplementary Confirmation Guarantees and Proofs}
\label{app:confirmation-results}
Theorem~\ref{prop:conditional-reserve} determines how many
lower-boundary checks BQ needs to confirm a candidate under
the nominal model. It also gives the coverage-optimal
confirmation rule for a fixed search policy and estimator.

\begin{theorem}[Adaptive Confirmation and Posterior Coverage]
\label{prop:conditional-reserve}
\label{prop:post-confirm}
Given search history $H$, let $q_{\mathrm{C}}$ and $q_{\mathrm{L}}$ be $P(A=a^\star\mid H)$ and $P(A<a^\star\mid H)$, respectively, for frozen candidate $a^\star$. Let $m_{\mathrm{L}}$ count resets at the lower boundary. If these replies are all zero and the upper check passes, the conditional error is
\[
 P(A\ne a^\star\mid H,F=1)
 =\frac{q_{\mathrm{L}}(1-p)^{m_{\mathrm{L}}}}{q_{\mathrm{C}}+q_{\mathrm{L}}(1-p)^{m_{\mathrm{L}}}}.
\]
The upper positive can come from $H$. At the OR endpoint $q_{\mathrm{L}}=0$, and at the AND endpoint no upper positive is required. Choosing $m_{\mathrm{L}}$ so that $(1-\varepsilon)q_{\mathrm{L}}(1-p)^{m_{\mathrm{L}}}\le\varepsilon q_{\mathrm{C}}$ bounds this error by $\varepsilon$. More generally, let $H_b$ denote the final node-level transcript after $b$ trials. For a fixed transcript distribution and estimator, define $R(H_b)=P(A\ne\widehat A\mid H_b)$. Confirming on $R(H_b)\le\varepsilon$ guarantees conditional error at most $\varepsilon$ at positive coverage. At an average error constraint, confirming in increasing order of $R(H_b)$ with possible cutoff randomization maximizes coverage.
\end{theorem}
\begin{proof}
See Appendix~\ref{app:selective-proof}.
\end{proof}
The more posterior mass remains below the candidate, the more
lower-boundary zeros may be needed to confirm it. For a fixed
search policy, confirming the estimates with the lowest
posterior risk first maximizes coverage under the average
error constraint.

Theorem~\ref{prop:robust-rates} bounds confirmation error when
BQ uses calibration data to account for uncertainty in the
response rates.

\begin{theorem}[Confirmation under Calibrated Response Uncertainty]
\label{prop:robust-rates}
\label{sec:robust-confirm}
Assume the prior is correct and the independent anchor record $C$ yields a region $\Theta(C)$ of coverage at least $1-\eta$ for the true pair $\theta=(\ell,p)$, where $\eta$ bounds the probability that $\Theta(C)$ misses $\theta$. Let $\vartheta$ denote a candidate rate pair in the region, and let $H$ be the search record. Confirm only when an upper bound on
\[
 \sup_{\vartheta\in\Theta(C)}P_\vartheta(A\ne\widehat A\mid C,H)
\]
is at most $\varepsilon$. For every $C$ whose region contains $\theta$, confirmed estimates have conditional error at most $\varepsilon$ at positive coverage. Marginally,
\[
 P(A\ne\widehat A,F=1)
 \le\varepsilon P(F=1)+(1-\varepsilon)\eta.
\]
\end{theorem}
\begin{proof}
See Appendix~\ref{app:robust-proof}.
\end{proof}
A wider calibration region can reduce coverage by making the
worst-case error larger. At overall coverage $c=P(F=1)>0$,
the marginal error among confirmed outputs is at most
$\varepsilon+(1-\varepsilon)\eta/c$. Thus calibration failures
can have a larger effect when confirmations are rare.

\subsection{Conditional Confirmation}
\label{app:selective-proof}
We prove the local confirmation error formula and the optimal ordering of posterior risks.

\subsubsection{Proof of Theorem~\ref{prop:conditional-reserve}}
Let $m_{\mathrm{U}}$ count resets at the upper boundary. For $a^\star\in\{2,\ldots,d-1\}$, conditional on $H$, lower-block acceptance has probability one when $A=a^\star$ and $(1-p)^{m_{\mathrm{L}}}$ when $A<a^\star$. A new upper block accepts with common probability $1-(1-p)^{m_{\mathrm{U}}}$ for all $A\le a^\star$ and zero otherwise. Gate draws are independent across blocks. Let $\beta=1-(1-p)^{m_{\mathrm U}}$ be the upper-block
acceptance probability for thresholds at or below $a^\star$.
Independence of the blocks and Bayes' rule give
\begin{align*}
 P(A=a^\star,F=1\mid H)&=\beta q_{\mathrm C},\\
 P(A<a^\star,F=1\mid H)&=\beta q_{\mathrm L}(1-p)^{m_{\mathrm L}},\\
 P(A\ne a^\star\mid H,F=1)
 &=\frac{\beta q_{\mathrm L}(1-p)^{m_{\mathrm L}}}
         {\beta q_{\mathrm C}+\beta q_{\mathrm L}(1-p)^{m_{\mathrm L}}}.
\end{align*}
The common factor cancels whenever confirmation has positive
probability. If $H$ already includes a positive at $a^\star$, the posterior assigns zero mass above $a^\star$ and the upper factor is one. At the OR endpoint the prior history permits no smaller threshold, so a positive confirms it exactly. At the AND endpoint there is no larger threshold and the upper check is omitted. An implementation may skip an unused check and use its queries at the other boundary. Duplicated queries that the original flag ignores integrate out of the flag likelihood. Solving the ratio inequality yields the allocation criterion. Averaging the conditional bound over confirmed search histories yields the stated conditional guarantee.

\subsubsection{Proof of Theorem~\ref{prop:post-confirm}}
Denote the posterior error given the final record by $L=R(H_b)$. For a confirmation rule with probability $g(H_b)\in[0,1]$ and positive coverage, its selective error is
\[
 \frac{\E[L g(H_b)]}{\E[g(H_b)]}.
\]
The pointwise cutoff immediately gives the first claim. For fixed coverage $c$, choose a cutoff $\lambda$ and a fraction at the atom $L=\lambda$ so that the lower-tail rule $g^\star$ has coverage $c$. If $g$ has the same coverage, then
\[
 \E[L(g-g^\star)]=\E[(L-\lambda)(g-g^\star)]\ge0.
\]
Below the cutoff both factors are nonpositive; above it both are nonnegative. Thus the lower-tail rule minimizes error at every given coverage. Taking the largest feasible coverage proves the result. The finite transcript space in the present experiment permits a maximal coverage via randomization at a boundary atom.

\subsection{Two-Rate Likelihood and Robust Confirmation Proof}
\label{app:robust-proof}
We derive the likelihood-based confidence bound and then account for calibration uncertainty.
For candidate $a$, let $u,v$ count positive and zero replies at ineligible queries, and let $s,t$ count positive and zero replies at eligible queries. These counts depend on $a$. Given the calibration data, the adaptive query kernels are common to each threshold hypothesis. Their factors cancel in posterior odds. Anchor observations at $0,d$ have eligibility zero and one respectively for every candidate, so their factors also cancel conditional on the rates. Let $\omega_a=P(A=a)$ denote the prior mass. The unnormalized posterior weight is
\[
 W_\theta(a)=\omega_a\ell^u(1-\ell)^v
                 p^s(1-p)^t.
\]
The likelihood ratio between eligible and ineligible candidates for a single response follows by cancellation of the prior. Taking the expected binary reply entropy and subtracting its expectation conditional on the threshold yields the information score in Section~\ref{sec:robust-confirm}, with score $h_2(\ell+(p-\ell)q_k)-(1-q_k)h_2(\ell)-q_k h_2(p)$ for posterior eligibility probability $q_k$.

For each anchor, use a two-sided Clopper--Pearson interval of miscoverage $\eta/2$. Bonferroni gives simultaneous coverage of the product of the intervals. On this rectangle, $x^u(1-x)^v$ achieves its maximum at $u/(u+v)$ clipped to the interval, and its minimum at an endpoint by log concavity. The factor is constant if $u=v=0$. Both factors are nonnegative, so multiplying the component extrema gives lower and upper bounds $W^-(a)$ and $W^+(a)$. The implemented lower confidence for candidate $\widehat a$ is
\[
 \frac{W^-(\widehat a)}
 {W^-(\widehat a)+\sum_{a\ne\widehat a}W^+(a)}.
\]
This is at most its posterior mass under every rate pair in the rectangle. A zero candidate lower bound supplies no positive confidence. Searching the full rectangle remains conservative even when some pairs violate $\ell<p$.
To prove Theorem~\ref{prop:robust-rates}, fix the true rates. On the event $G=\{\theta\in\Theta(C)\}$ each confirmed history has posterior error at most $\varepsilon$. Integrating over histories conditional on any such $C$ proves the first statement. On $G^c$ the error indicator is bounded by one, giving
\begin{align}
 P(A\ne\widehat a,F=1)
 &\le\varepsilon P(F=1,G)+P(F=1,G^c)\\
 &=\varepsilon P(F=1)+(1-\varepsilon)P(F=1,G^c)\\
 &\le\varepsilon P(F=1)+(1-\varepsilon)\eta.
\end{align}
The separate coverage term matters when interpreting the error conditional on confirmation across all calibration outcomes.

\section{Local BQ with Reserved Confirmation}
\label{app:local-bq-algorithm}
The following variant uses a local budget of $b$ trials and
reserves $m$ trials per boundary to
confirm a node-level candidate $a^\star$. The lower and
upper counts are $k_-$ and $k_+$, respectively. For
$s\in\{-,+\}$, $y_{s,i}$ is reply $i$ in block $s$ and $F_s$
indicates whether that check passes.

\begin{algorithm}[t!]
\caption{BQ with Reserved Confirmation}\label{alg:bq}
\begin{algorithmic}[1]
\REQUIRE Prior $\omega_0$ on $[d]$, $d\ge2$, gate $p\in(0,1]$,\\ total reset budget $b$, integer block size $1\le m\le b/2$
\ENSURE Estimate $\widehat A$ and confirmation flag $F\in\{0,1\}$
\STATE $\omega\gets\omega_0$
\STATE \textit{Use the remaining resets to search for a threshold.}
\FOR{$t=1,\ldots,b-2m$}
  \STATE $k\gets\min\arg\max_{1\le j<d} J_p(q_j(\omega))$
  \STATE $y\gets\operatorname{Reset}(k)$, $\omega\gets\mathcal B(\omega;k,y)$
\ENDFOR
\STATE \textit{Freeze the candidate after the search.}
\STATE \textit{Use the available boundary at either endpoint.}
\STATE $a^\star\gets\max\arg\max_{a\in[d]}\omega_a$
\STATE $k_-\gets\max(1,a^\star-1)$,\quad $k_+\gets\min(a^\star,d-1)$
\STATE \textit{Probe below the candidate, then at the candidate.}
\STATE \textit{Update the posterior after every reply.}
\FOR{$s\in(-,+)$ in order}
  \FOR{$i=1,\ldots,m$}
    \STATE $y_{s,i}\gets\operatorname{Reset}(k_s)$
    \STATE $\omega\gets\mathcal B(\omega;k_s,y_{s,i})$
  \ENDFOR
\ENDFOR
\STATE \textit{Require silence below and a positive at the candidate.}
\STATE \textit{Treat a missing endpoint check as passed.}
\STATE $F_-\gets\one\{a^\star=1\ \text{or}\ \sum_i y_{-,i}=0\}$
\STATE $F_+\gets\one\{a^\star=d\ \text{or}\ \sum_i y_{+,i}>0\}$
\IF{$F_-F_+=1$}
  \STATE \textbf{return} $(a^\star,1)$
\ENDIF
\STATE \textit{If a check fails, report the updated MAP without a flag.}
\STATE $\mathcal{M}\gets\arg\max_{a\in[d]}\omega_a$
\STATE \textbf{return} $(\min\mathcal{M},\,0)$
\end{algorithmic}
\end{algorithm}

\section{Joint Identifiability with Unknown Parents}
\label{app:unknown-parents}
Consider a target with a known pool of candidate inputs $V_0$ and an unknown nonempty parent set $S\subseteq V_0$. Let $1\le a\le |S|$ be its unknown threshold and let $p>0$ be its gate success probability. Suppose an experiment can clamp every input in $V_0$ independently and observe the local output. If $X$ is the subset clamped to one, the probability of a positive reply is
\[
 P(Y=1\mid \operatorname{do}(X))=p F_{S,a}(X),
 \qquad F_{S,a}(X)=\one\{|X\cap S|\ge a\}.
\]
Here $\operatorname{do}(X)$ clamps the complement of $X$ to zero. The collection of all intervention laws determines $F_{S,a}$ because $p>0$. In turn,
\[
 a=\min_{X\subseteq V_0:\,F_{S,a}(X)=1}|X|.
\]
Every positive set contains at least $a$ parents, and any $a$ parents form a positive set, proving the equality. The parents are exactly the coordinates that can change eligibility:
\[
 S=\{j\in V_0:\ \exists X\subseteq V_0\setminus\{j\},
             \ F_{S,a}(X\cup\{j\})>F_{S,a}(X)\}.
\]
A coordinate outside $S$ leaves the count unchanged. For $j\in S$, choose $X$ to contain exactly $a-1$ elements of $S\setminus\{j\}$. Adding $j$ then crosses quorum. This proves joint identifiability from unrestricted local intervention laws. The argument uses the complete family of laws and leaves the finite-sample graph recovery problem under limited interventions open.

\section{Additional Local Recovery Experiments}

\subsection{Conditional Confirmation under a Common Reset Budget}
\label{sec:selective-results}
We compare symmetric and asymmetric blocks, adaptive reservation, and full-budget information gain followed by posterior confirmation. Confidence cutoffs are selected on independent development simulations for conditional error targets of 5\%, 10\% and 20\%. Evaluation uses fresh uniform-threshold runs and separate OR, central and AND cohorts.

\newcommand{\SelectiveRows}{
Symmetric & 5.97 & 5.87 & 8.34 & 43.05\\
Asymmetric & 9.52 & 7.53 & 9.60 & 44.70\\
Adaptive & 25.78 & 5.56 & 6.61 & 45.48\\
Posterior & 39.62 & 8.25 & 9.23 & 69.22\\
}

\begin{table}[t]
\caption{Confirmation at $p=.2$, $b=40$, target 10\%, and uniform thresholds. Entries are percentages. Upper is the pointwise one-sided 95\% conditional error limit.}
\label{tab:selective}
\centering\small
\setlength{\tabcolsep}{3.5pt}
\begin{tabular}{lrrrr}
\toprule
Method & Coverage & Error & Upper & Accuracy\\
\midrule
\SelectiveRows
\bottomrule
\end{tabular}
\end{table}
Posterior confirmation gives 39.62\% coverage and 36.35\% correct confirmations over all runs. Its conditional error rises to 23.51\% under the gate shift and 34.41\% under leakage with the frozen cutoff. The source reports the remaining budgets, targets, and fixed-threshold cohorts.

\newcommand{\HorizonNominalRows}{
57--62 & 66.23 & 44.07 & 50.39 & 68 / 324 & 85 / 268 \\
63 & 100.00 & 95.68 & 88.11 & 0 / 8 & 0 / 22 \\
AND & 0.00 & 100.00 & 100.00 & 187 / 0 & 187 / 0 \\
Uniform & 68.92 & 68.24 & 68.67 & 279 / 360 & 290 / 319 \\
}

\newcommand{\HorizonRobustRows}{
BQ & 52.12 & 2.48 & 4.38 & 6.87 & 0 / 0 \\
One step & 52.42 & 1.16 & 5.04 & 9.25 & 22 / 180 \\
First passage & 52.12 & 2.98 & 5.03 & 7.36 & 93 / 32 \\
Combined & 52.26 & 2.98 & 5.03 & 7.36 & 93 / 32 \\
}

\subsection{Screened Entry and First-Passage Queries}
On a fresh paired cohort, screening reduces the net loss at thresholds 57--62 from 256 to 183 while retaining all 187 correct AND estimates. Screening uses more lower-boundary resets and therefore leaves fewer upper-boundary trials for threshold 63. Table~\ref{tab:horizon-nominal} shows that its accuracy at 63 decreases even as uniform accuracy improves relative to the existing guard.
\begin{table}[t]
\caption{Fresh nominal comparison at $p=.20$. Recovery rates are absolute; paired gains / losses are against BQ. Each method uses 40 resets.}
\label{tab:horizon-nominal}
\centering\scriptsize\setlength{\tabcolsep}{2.8pt}
\begin{tabular}{lrrrrr}
\toprule
 & \multicolumn{3}{c}{Recovery (\%)} & \multicolumn{2}{c}{Gains / Losses}\\
\cmidrule(lr){2-4}\cmidrule(lr){5-6}
Threshold & BQ & Existing & Screened & Existing & Screened\\
\midrule
\HorizonNominalRows
\bottomrule
\end{tabular}
\end{table}
We isolate computational tightening on the same BQ records, then compare query policies at a shared certificate precision and with first-confirmation retention. Tightening alone adds one confirmation on fresh BQ records (296 to 297). In contrast, first-passage queries yield 358 confirmations (2.98\%) with 18 errors and a one-sided 95\% upper limit of 7.36\%. Relative to same-precision BQ, 93 runs gain confirmation and 32 lose it. The combined policy has the same confirmation counts and 52.26\% exact recovery, compared with 52.12\% for BQ. First-passage queries score actions by the probability of passing the robust confirmation criterion within a short simulated continuation.
\begin{table}[t]
\caption{Fresh paired 40-reset comparison with $(\ell,p)=(.01,.20)$ and the same $16\times16$ certificate and retention rule. The columns give exact recovery, coverage, conditional error, its one-sided 95\% upper limit, and paired confirmation. All numerical rates are percentages.}
\label{tab:horizon-robust}
\centering\scriptsize\setlength{\tabcolsep}{2.6pt}
\begin{tabular}{lrrrrr}
\toprule
Policy & Acc. & Cov. & Err. & U95 & Gains / Losses\\
\midrule
\HorizonRobustRows
\bottomrule
\end{tabular}
\end{table}

\subsection{Fixed-Budget Adaptations of Recent Search Rules}
\label{app:recent-baselines}
We adapt the query rules of \citet{gretta2024,dereniowski2025} to a finite ordered threshold and a common reset count. The two published algorithms address different response and stopping protocols. We use a uniform prior, the same feasible interior counts and gate draws as in the other methods, and a smallest-mode MAP estimate at the budget. The original algorithms' guarantees concern their respective protocols.

\textit{BayesLearn \citep{gretta2024}.}
We retain its fractional quantile, nearest feasible query, and fractional weight update. Let $q^\star$ be the capacity-achieving eligible mass for the one-sided response, as defined in Appendix~\ref{app:capacity-support}. Choose the pivot $j$ at which the posterior cumulative mass first reaches $q^\star$, and let $z$ be the fraction of its posterior mass required to reach that target from the previous cumulative mass. The physical query rounds to $j-1$ or $j$ by the nearest split, clipped to the interior range. The virtual update assigns eligibility zero above $j$, one below it, and $z$ at $j$. It uses the corresponding Bernoulli reply probabilities under the nominal gate. We evaluate the Bayesian learning component with terminal MAP under the fixed budget.

\textit{Randomized MWU \citep{dereniowski2025}.}
We retain the interpolation rule between the two cumulative masses bracketing the median, now taking $q^\star=1/2$ in the pivot calculation. Query the upper cut with probability $z$ and the lower cut otherwise, with the same interior clipping. The multiplicative likelihood update uses the physical query and the native one-sided reply distribution. A single reset is charged at every step. The random choices are independently seeded.
The comparisons use shared independent evaluation trajectories and fixed BQ configurations selected on development data. The CSV reports paired wins, losses, and exact one-sided discordance tests for both rules.

\subsection{Passive Recovery on Votes from Handwritten Images}
\label{sec:image-replay}
We used the 1,797-image optical digit subset \citep{alpaydin1998digits} distributed by scikit-learn. Nine fixed logistic classifiers predict digit parity from overlapping $4\times4$ crops of each $8\times8$ image. The fit, count calibration, and evaluation partitions contain 718, 539, and 540 disjoint images, respectively. A programmable verifier sums the votes and applies a specified quorum and a simulated independent gate with $p=.5$.
For each sample size we drew 20,000 transcripts by resampling images from the evaluation partition and drawing fresh gates. At 24 observations, the adjacent pair $(4,5)$ gives 19.32\% error and the nonadjacent pair $(2,7)$ gives 0.41\%. Table~\ref{tab:r8-image} distinguishes predictions using the calibration count law from evaluation-law calculations. The latter agree with observed errors to within 0.12 percentage points for all four pairs. The calibration-law discrepancies include differences between the empirical count histograms.

\begin{table}[t]
\centering\small
\caption{Pairwise Bayes error (percent) on image votes at $n=24$. The two predicted columns use the respective count distributions in Eq.~\eqref{eq:pair-passive}.}
\label{tab:r8-image}
\begin{tabular}{lrrr}
\toprule
Pair & Calibration & Evaluation & Observed \\
\midrule
$(1,2)$ & 14.57 & 17.19 & 17.30 \\
$(4,5)$ & 17.97 & 19.30 & 19.32 \\
$(8,9)$ & 9.52 & 9.78 & 9.89 \\
$(2,7)$ & 0.35 & 0.47 & 0.41 \\
\bottomrule
\end{tabular}
\end{table}

Figure~\ref{fig:r9-profile} tests both exact MAP formulas across all nine thresholds. At $n=24$, both rules attain 67.29\% mean observed recovery, compared with 67.23\% for the evaluation-law formula. At $A=4$, however, largest and smallest MAP attain 61.37\% and 47.57\%, respectively.
To propagate calibration uncertainty, we resampled the 539 calibration images 10,000 times and recomputed each exact accuracy from the resampled count distribution. For largest MAP at $A=3$, the 56.75\% prediction has a pointwise 95\% bootstrap interval of [44.34, 67.26]\%, while the evaluation replay gives 42.11\%. The interval represents finite calibration sampling and conditions on the fitted classifiers and the response model. It does not include evaluation-set or distribution-shift uncertainty.

\subsection{Threshold-Wise Recovery at 40 Episodes}
\label{sec:threshold-profiles}
\begin{figure}[ht]
\centering
\includegraphics[width=.88\textwidth]{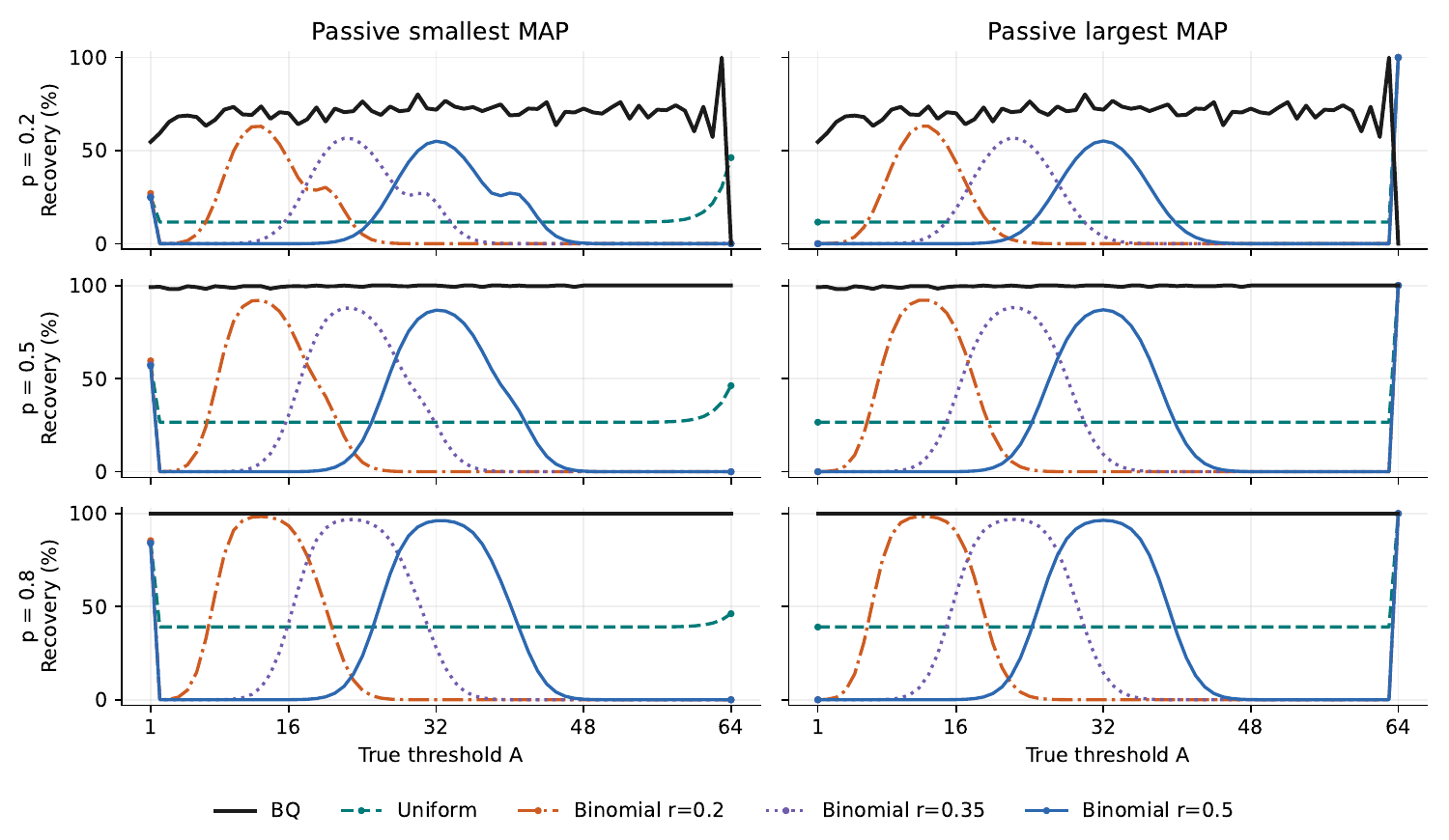}
\caption{Threshold-wise exact recovery at 40 episodes for BQ
(simulated) and passive MAP (analytical). The columns show
passive smallest and largest MAP. Each row fixes the gate
success probability $p$. True thresholds $A=1$ and $A=64$
are OR and AND, respectively.}
\label{fig:threshold-recovery-profiles}
\end{figure}

Figure~\ref{fig:threshold-recovery-profiles} reports
$P(\widehat A=a\mid A=a)$ for every $a\in[64]$ at 40 episodes.
We group the same BQ runs by their true threshold and compute
the exact passive profiles for both MAP tie rules using
Theorem~\ref{thm:multi} and Eq.~\eqref{eq:smallest-accuracy}.
The BQ curve uses smallest MAP and is repeated in both columns.

\noindent\emph{Intermediate thresholds.}
At $p=.5$ and $A=32$, BQ recovered all 234 runs. Passive
smallest MAP gives $26.57\%$ under uniform counts and $86.77\%$
under the binomial law with $r=.5$. With $r=.2$, its recovery
at $A=32$ is below $.01\%$, while it reaches $92.08\%$ at
$A=13$, near the count distribution's mean. With $r=.35$,
recovery at $A=22$ reaches $87.88\%$. The binomial count
distribution can therefore favor particular thresholds even
when its prior-averaged recovery is lower than under uniform counts.

\noindent\emph{OR and AND.}
At $p=.5$, BQ achieves $99.12\%$ at OR and $100\%$ at AND
in the sampled runs. Under uniform counts, passive smallest
MAP recovers OR and AND at $57.64\%$ and $46.21\%$,
respectively. Passive largest MAP gives $26.57\%$ at OR and
$100\%$ at AND. For largest MAP, the AND value follows from
the upper endpoint of the MAP set always being $64$ when
$A=64$. Smallest MAP recovers AND only if $K=63$ occurs,
which is extremely rare under the tested binomial laws.
At the weaker gate $p=.2$, BQ recovers OR in $54.66\%$
of its runs and AND in none of the 250 AND runs, even though
its pooled recovery is $69.62\%$. Thus the tie rule and the
threshold-specific availability of separating counts matter
when interpreting endpoint recovery.

\subsection{Diagnosing AND Failures and Near-Endpoint Tradeoffs}
\label{sec:and-diagnosis}
We replay the $p=.2$ BQ cohort behind the threshold profiles.
All 250 AND records end at $\widehat A=63$, and none contains
a trial at $K=63$. In the nominal model, AND yields a zero-only
record at all counts that BQ can select. For any such record,
thresholds 63 and 64 have equal likelihood unless $K=63$ was
tested. BQ reports the smaller MAP candidate on a tie. A zero
at $K=63$ multiplies the posterior odds of 64 versus every
lower threshold by $1/(1-p)=1.25$, making 64 the unique MAP
under the uniform prior. Thus the baseline failure comes from
the count choices on this zero-only path and the final
tie rule.

\newcommand{\AndRecoveryRows}{%
57 & 71.50 & 60.07 & 63.37 \\
58 & 67.60 & 62.13 & 53.43 \\
59 & 69.23 & 53.70 & 59.43 \\
60 & 60.77 & 51.30 & 55.40 \\
61 & 73.90 & 39.87 & 67.80 \\
62 & 58.93 & 0.00 & 1.47 \\
63 & 100.00 & 95.33 & 91.47 \\
64 & 0.00 & 100.00 & 100.00 \\
57--62 & 66.99 & 44.51 & 50.15 \\
57--63 & 71.70 & 51.77 & 56.05 \\
}

\begin{table}[t]
\centering
\caption{Exact recovery (percent) at $p=.2$ on a fresh paired
cohort with 3,000 runs per threshold. Every policy uses 40
trials. Range rows average equally over their thresholds.}
\label{tab:and-diagnosis}
\small
\setlength{\tabcolsep}{4pt}
\begin{tabular}{@{}lrrr@{}}
\toprule
True threshold & BQ & Existing guard & Screened guard \\
\midrule
\AndRecoveryRows
\bottomrule
\end{tabular}
\end{table}

We compare the two guards on a fresh,
balanced cohort of thresholds 57--64. The policies retain the
same prior on all 64 candidates and share gate uniforms by trial
index. After 25 trials, the existing guard can redirect an
all-zero path to $K=62$ and then to $K=63$. The screened guard
uses the posterior mass of the upper pair to decide when to
advance from $K=62$ to $K=63$. Both return to search after a
positive response. Table~\ref{tab:and-diagnosis} shows that
both guards recover all 3,000 AND runs. Screening raises
average recovery across 57--63 from $51.77\%$ to $56.05\%$
relative to the existing guard, with BQ at $71.70\%$.
The loss concentrates at 62, where recovery falls from
$58.93\%$ to $1.47\%$ under screening. A zero at $K=63$
favors AND over all lower thresholds and does not distinguish
62 from 63. Redirecting the late budget to the upper boundary
can leave too little evidence to resolve those lower candidates.
At 63, screening recovers $91.47\%$, compared with $95.33\%$
for the existing guard and $100\%$ for BQ.

\section{Extended Recovery Experiments}
\label{app:extended-recovery-experiments}
\subsection{Local Active Search Curves and Endpoint Effects}
Figure~\ref{fig:curves} compares the recovery curves of the
information-gain BQ rule, posterior-median bisection, and
uniform intervention counts. At $p=.5$ and 20 interventions,
their recovery rates are $89.58\%$, $85.84\%$, and $15.71\%$,
respectively.

\noindent\emph{Near-endpoint tradeoff.}
Theorem~\ref{thm:pair} identifies the separating count
for the upper pair.
At $p=.2$, BQ makes no $K=63$ query on the 250 AND runs in
the threshold-profile cohort and returns 63 on every run.
On a fresh balanced cohort with 40 trials per run, the screened
guard recovers all 3,000 AND cases. Its mean recovery across
thresholds 57--63 is $56.05\%$, compared with $71.70\%$ for BQ
and $51.77\%$ for the existing guard. Appendix~\ref{sec:and-diagnosis}
gives the mechanism, and Appendix Table~\ref{tab:and-diagnosis}
reports the individual thresholds.

\subsection{Additional Graph-Wide Budget Comparisons}
This experiment extends the comparison in
Theorem~\ref{thm:graph-recovery} to BQ with equal trial
allocation and reports prior-averaged accuracy.
We use the same independent-star model with $d=8$, $p=.5$,
and $M\in\{4,16\}$ targets. Each true threshold is drawn
independently and uniformly from $[8]$. At total budget $b$,
the active methods spend $b/M$ single-target trials per node.
BQ uses the information-gain query rule and reports the
smallest terminal MAP estimate at every node. Repeated binary
search divides its per-node budget equally across its three
comparisons. Passive MAP uses $b$ shared episodes and returns
the largest MAP estimate at each node. We estimate BQ recovery
over 12,000 graph draws per target count, reusing prefixes
across budgets, and compute exact recovery for the other two
methods from their node-wise probabilities.

\newcommand{\GraphBQRows}{%
4 & 48 & 86.28 & 68.32 & 55.91 \\
4 & 96 & 99.78 & 97.68 & 79.32 \\
4 & 192 & 100.00 & 99.99 & 95.22 \\
4 & 384 & 100.00 & 100.00 & 99.76 \\
16 & 48 & 0.00 & 0.00 & 9.77 \\
16 & 96 & 0.39 & 0.16 & 39.59 \\
16 & 192 & 53.05 & 21.79 & 82.22 \\
16 & 384 & 99.40 & 91.04 & 99.06 \\
}

\begin{table}[t]
\centering\small
\caption{Simultaneous recovery of every threshold (percent)
at equal total counts of active trials or passive episodes.
BQ entries are simulation estimates, and the other entries
are exact under the independent-star model.}
\label{tab:graph-bq}
\setlength{\tabcolsep}{3pt}
\begin{tabular}{@{}rrrrr@{}}
\toprule
Targets & Budget & BQ & Binary search & Passive MAP \\
\midrule
\GraphBQRows
\bottomrule
\end{tabular}
\end{table}

With four targets and 48 trials or episodes, BQ recovers
$86.28\%$ of graphs, compared with $68.32\%$ for repeated
binary search and $55.91\%$ for passive MAP
(Table~\ref{tab:graph-bq}). At 16 targets and budget 192,
passive MAP reaches $82.22\%$ versus $53.05\%$ for BQ.
At budget 384, BQ reaches $99.40\%$ and passive MAP
$99.06\%$. These averages are over threshold vectors drawn
from the stated prior. The preceding budget guarantees in
Table~\ref{tab:graph-recovery} concern worst-case vectors.

\subsection{Passive Count-Distribution Sensitivity}
\paragraph{Node-level comparison at equal budgets.}
\label{sec:full-candidate-comparison}
This comparison uses the passive accuracy formula in
Theorem~\ref{thm:multi} and measures BQ accuracy empirically
over all candidates. The unknown threshold is
uniform on $[64]$. Both use the nominal model and the same
gate success probability $p$ and episode budget $n$. BQ selects
one intervention count per trial using the information-gain
rule used in Figure~\ref{fig:curves}. We rerun the same 16,000
seeded trajectories per gate setting and score every MAP estimate.
Passive MAP receives $n$ independent pairs under one of four
count distributions. We use discrete uniform counts on
$\{0,\ldots,64\}$ and binomial counts $\operatorname{Bin}(64,r)$
with parent activation probabilities $r\in\{.2,.35,.5\}$.
We compute exact prior-averaged recovery from
Theorem~\ref{thm:multi}. Both passive MAP tie rules have the
same average accuracy. Because BQ sets the counts directly,
its comparison curve is shared across the four passive laws.

\newcommand{\FullCandidateRecoveryRows}{%
$0.2$ & 10 & 7.49 & 4.55 & 4.45 & 4.49 & 4.50 \\
$0.2$ & 20 & 20.09 & 7.45 & 6.88 & 7.02 & 7.05 \\
$0.2$ & 40 & 69.62 & 12.98 & 10.68 & 11.13 & 11.24 \\
$0.5$ & 10 & 35.68 & 8.88 & 8.02 & 8.21 & 8.26 \\
$0.5$ & 20 & 89.58 & 15.65 & 12.25 & 12.88 & 13.03 \\
$0.5$ & 40 & 99.64 & 27.72 & 17.19 & 18.70 & 19.10 \\
$0.8$ & 10 & 88.72 & 13.03 & 10.84 & 11.27 & 11.38 \\
$0.8$ & 20 & 99.74 & 23.16 & 15.68 & 16.86 & 17.17 \\
$0.8$ & 40 & 100.00 & 40.02 & 20.29 & 22.60 & 23.24 \\
}

\begin{table}[t]
\centering
\caption{Exact threshold recovery rates (percent) over 64
candidates at equal episode budgets. BQ entries are simulation
estimates. Passive MAP entries are exact. The $r$ columns use
binomial count distributions.}
\label{tab:full-candidate-recovery}
\small
\setlength{\tabcolsep}{3pt}
\begin{tabular}{@{}rrrrrrr@{}}
\toprule
 & & & \multicolumn{4}{c}{Passive MAP} \\
\cmidrule(l){4-7}
$p$ & $n$ & BQ & Uniform & $r=.2$ & $r=.35$ & $r=.5$ \\
\midrule
\FullCandidateRecoveryRows
\bottomrule
\end{tabular}
\end{table}

At $p=.5$ and $n=40$, passive MAP recovers $27.72\%$ under
uniform counts and $17.19$--$19.10\%$ under the binomial
laws. BQ recovers $99.64\%$ in the same number of episodes
(Table~\ref{tab:full-candidate-recovery}). For a fixed total
probability on the separating counts $1,\ldots,63$, the
uniform-prior recovery formula favors spreading that mass
evenly because $1-(1-pm)^n$ is concave in the count mass $m$.
Concentrated binomial laws give fewer observations at many
threshold boundaries. Reflecting $r$ to $1-r$ preserves
average passive accuracy by permuting the separating count
masses, though it can change threshold-wise accuracy.
Equal episode budgets can have different acquisition costs.

\subsection{Graph-Wide Episode Requirements}

We compare the sufficient budgets in
Theorems~\ref{thm:graph-recovery} and~\ref{thm:graph-passive}
with exact model calculations
on $M$ disjoint stars with
$d$ independent Bernoulli$(.5)$ sources per target, gate
success $p=.5$, and graph-wide error target $.05$.
The graph is known and thresholds are unknown.
Recovery means getting every target threshold right.

\newcommand{\GraphRecoveryRows}{%
4 & 4 & 64 & 64 & 33 & 33 \\
16 & 4 & 320 & 320 & 44 & 44 \\
4 & 8 & 96 & 96 & 278 & 279 \\
16 & 8 & 480 & 480 & 365 & 367 \\
4 & 16 & 144 & 144 & 35739 & 35896 \\
16 & 16 & 704 & 704 & 47056 & 47252 \\
}

\begin{table}[t]
\centering\small
\caption{Worst-case budgets for at least $95\%$ graph recovery
on independent stars. Active counts are single-target trials.
Passive counts are episodes observing all targets.}
\label{tab:graph-recovery}
\setlength{\tabcolsep}{3pt}
\begin{tabular}{@{}rrrrrr@{}}
\toprule
 & & \multicolumn{2}{c}{Active} & \multicolumn{2}{c}{Passive} \\
\cmidrule(lr){3-4}\cmidrule(l){5-6}
$M$ & $d$ & Fixed & Bound & Exact & Bound \\
\midrule
\GraphRecoveryRows
\bottomrule
\end{tabular}
\end{table}

Table~\ref{tab:graph-recovery} reports exact calculations under
the model. For active recovery, we take the smallest fixed
per-comparison repetition count that meets the target and
charge the full binary-search depth at every node. For passive
recovery, we take the smallest number of shared episodes meeting
the target for node-wise largest MAP. Exact graph success
factors across the independent stars in this design. The
bound columns use the corresponding graph-wide theorem with equal
error allocations. With four targets, passive recovery uses
33 episodes at $d=4$ and 278 at $d=8$, while active recovery
uses 64 and 96 trials, respectively. With 16 targets at
$d=8$, the comparison reverses because the active policy
visits each target separately. Equal counts of trials and
episodes need not have equal acquisition costs.

\subsection{Published Search Rules Across Budgets}
\newcommand{\RecentBaselineRows}{
BQ & \textbf{23.97} & \textbf{71.18} & \textbf{97.55} & \textbf{90.06} & \textbf{99.72} & \textbf{100.00} & \textbf{99.64} & \textbf{100.00} & \textbf{100.00} \\
ECED \citep{chen2017eced} & 22.64 & 64.97 & 92.57 & 82.25 & 98.67 & \textbf{100.00} & 99.06 & \textbf{100.00} & \textbf{100.00} \\
Median \citep{waeber2013} & 21.64 & 68.97 & 95.07 & 86.62 & 99.24 & \textbf{100.00} & 99.34 & \textbf{100.00} & \textbf{100.00} \\
KG-small \citep{frazier2008kg} & 14.25 & 36.04 & 83.52 & 28.19 & 59.33 & 99.98 & 32.21 & 62.77 & \textbf{100.00} \\
KG-large \citep{frazier2008kg} & 7.56 & 14.15 & 26.86 & 16.47 & 32.99 & 64.21 & 26.40 & 51.44 & 98.50 \\
BayesLearn \citep{gretta2024} & 19.83 & 62.77 & 91.00 & 82.42 & 97.23 & 99.87 & 97.88 & 99.89 & \textbf{100.00} \\
Randomized MWU \citep{dereniowski2025} & 21.84 & 66.39 & 93.20 & 83.79 & 98.81 & \textbf{100.00} & 98.91 & 99.99 & \textbf{100.00} \\
}

\begin{table}[t]
\centering\small
\caption{Exact threshold recovery (\%) under matched reset budgets. Bold marks the highest observed accuracy at the displayed precision. The BayesLearn and randomized MWU columns use the fixed-budget adaptations described in Appendix~\ref{app:recent-baselines}.}
\label{tab:r10-full}
\setlength{\tabcolsep}{2.7pt}
\begin{tabular*}{\textwidth}{@{\extracolsep{\fill}}l*{9}{r}@{}}
\toprule
 & \multicolumn{3}{c}{$p=.2$} & \multicolumn{3}{c}{$p=.5$} & \multicolumn{3}{c}{$p=.8$}\\
\cmidrule(lr){2-4}\cmidrule(lr){5-7}\cmidrule(lr){8-10}
Algorithm / Resets & 20 & 40 & 80 & 20 & 40 & 80 & 20 & 40 & 80\\
\midrule
\RecentBaselineRows
\bottomrule
\end{tabular*}
\end{table}

At $p=.2$ with 40 resets, BQ recovers 71.18\% of thresholds, compared with 62.77\% for BayesLearn and 66.39\% for randomized MWU. The paired comparison favors BQ in 14 of 18 paired tests after Bonferroni correction at 5\%.

\section{Additional Graph-Wide Validation}
\label{app:graph-validation}

\subsection{Replaying the Last Intervention}
We draw 12,000 independent-star graphs with 16 targets,
$d=8$, and $p=.5$. Thresholds are independently uniform on
$[8]$. The shared prefix contains 191 trials from the
round-robin allocation of the information-gain BQ rule.
We preserve each node's posterior and trial count before
evaluating the last action. For scheduled and posterior-risk
selection, BQ chooses the count within the selected node.
The max-gain rule ranks every feasible node-count pair by
$M_v(k)/c_v$. All three use the smallest terminal MAP rule
and the same gate uniforms indexed by node and local trial.
For each final action $(v,k)$, we average the prediction
$W M_v(k)/c_v$ over the recorded histories. We also apply
that action to its held-out response and score whether the
entire vector is correct. The max-gain rule optimizes the
predicted conditional success on each history. Its observed
success can differ from the predicted ordering in a finite sample.

\begin{table}[ht]
\centering
\caption{Whole-graph recovery after the last intervention.
Predicted and observed rates are percentages. Gains and losses
are relative to scheduled BQ on the paired records.}
\label{tab:last-trial-validation}
\begin{tabular}{lrrrr}
\toprule
Final action & Predicted & Observed & Gains & Losses \\
\midrule
Scheduled BQ & 52.95 & 53.03 & -- & -- \\
Posterior-risk BQ & 57.61 & 57.56 & 692 & 148 \\
Max-gain last trial & 57.85 & 57.57 & 703 & 158 \\
\bottomrule
\end{tabular}
\end{table}

Posterior-risk BQ has a larger conditional gain than scheduled
BQ on 10,450 histories and a smaller gain on 62. The remainder
are ties at numerical precision. On the 1,722 histories
where the selected node has two positive-mass candidates and
the larger threshold is MAP, its predicted gain equals the
maximum over all feasible actions, as stated in
Theorem~\ref{thm:adaptive-graph-allocation}.

\subsection{Layered Graph with Shared Upstream Parents}
Number the eight upstream targets and the eight downstream
targets from $0$ to $7$ within each layer. Upstream targets
each have eight private Bernoulli$(.5)$ sources. Downstream
target $j$ has four private Bernoulli$(.5)$ sources and
upstream parents $j,j+1,j+2,j+3$ modulo eight. All sources
and gates are fresh and mutually independent across episodes.
Thresholds are independently uniform on $[8]$ and gates have
$p=.5$. For episode $i$ the downstream parent count is
\[
 K_{\mathrm{down},j}^{(i)}
 = S_j^{(i)} + \sum_{r=0}^{3}X_{\mathrm{up},(j+r)\bmod8}^{(i)},
 \qquad S_j^{(i)}\sim\operatorname{Bin}(4,.5).
\]
In particular, the distribution of the count changes with
upstream thresholds. Node-wise largest MAP uses passive
records from the same episodes, so the graph-level recovery
rates are measured jointly by simulation rather than
computed as products of per-node accuracies.

\end{document}